\documentclass{article}

\PassOptionsToPackage{table,dvipsnames}{xcolor}

\usepackage{microtype}
\usepackage{graphicx}
\usepackage{subcaption}
\usepackage{booktabs}
\usepackage{multirow}
\usepackage{array}
\usepackage{xcolor}
\usepackage{colortbl}
\usepackage{xspace}
\usepackage{listings}

\definecolor{codegreen}{HTML}{148486}
\definecolor{codekw}{HTML}{AC354A}
\lstdefinestyle{pycode}{
  language=Python,
  basicstyle=\fontsize{7.1pt}{9.1pt}\ttfamily,
  keywordstyle=\color{codekw}\bfseries,
  commentstyle=\color{codegreen},
  columns=fixed,
  basewidth=0.51em,
  keepspaces=true,
  showstringspaces=false,
  aboveskip=2pt,
  belowskip=2pt
}

\usepackage{hyperref}

\usepackage[preprint]{arxiv_preprint}

\usepackage{amsmath}
\usepackage{amssymb}
\usepackage{mathtools}
\usepackage{amsthm}

\usepackage[capitalize,noabbrev]{cleveref}

\theoremstyle{plain}

\theoremstyle{definition}

\theoremstyle{remark}

\newcolumntype{x}[1]{>{\centering\arraybackslash}p{#1pt}}
\renewcommand{\paragraph}[1]{\vspace{1.2mm}\noindent\textbf{#1}}
\newcommand{\method}{InL\xspace}
\preprinttitlerunning{Eliminating Classifier-Free Guidance in Diffusion Transformers with One Linear Layer}

\begin{document}

\twocolumn[
  \preprinttitle{Eliminating Classifier-Free Guidance in Diffusion Transformers\texorpdfstring{\\}{ }with One Linear Layer}

  \preprintsetsymbol{corr}{*}

  \begin{preprintauthorlist}
    \preprintauthor{Bocheng Li}{ustc,skl}
    \preprintauthor{Linli Xu}{ustc,skl,corr}
  \end{preprintauthorlist}

  \preprintaffiliation{ustc}{University of Science and Technology of China}
  \preprintaffiliation{skl}{State Key Laboratory of Cognitive Intelligence}

  \preprintcorrespondingauthor{Bocheng Li}{bcli@mail.ustc.edu.cn}
  \preprintcorrespondingauthor{Linli Xu}{linlixu@ustc.edu.cn}

  \preprintkeywords{Diffusion Transformers, Classifier-Free Guidance, Flow Matching, Generative Modeling}

  \vskip 0.3in
]

\printAffiliationsAndNotice{\textsuperscript{*}Corresponding author. }

\begin{abstract}
Classifier-Free Guidance (CFG) is standard in Diffusion Transformers, yet running conditional and unconditional passes doubles compute.
Prior alternatives rely on guided teachers, modified losses, or multi-block adapters.
We show that one linear layer can eliminate CFG on a frozen backbone under its original denoising mean squared error (MSE) loss.
Even when unguided samples appear blurry, pre-trained models encode semantic features in deep blocks.
One input linear layer (\method) feeds normalized deep features into the first block so every self-attention block uses global semantics.
Training \method directly with MSE stalls near the conditional mean, so we pair it with two temporary upper-half shortcuts during training and discard them at inference.
Deep features vary little across steps, so caching previous-step features runs $N$-step sampling in $N$ function evaluations (NFE) at half the compute of CFG.
Across five ImageNet-256 models ($130\text{M}$--$675\text{M}$), \method scales with capacity, surpasses $500$-NFE CFG in $250$ NFE on DiT-XL/2 ($1.76$ FID) and SiT-XL/2 ($1.90$ FID), and reaches $1.32$ FID on REPA-SiT-XL/2.
It lowers zero-shot MS-COCO FID from $23.20$ to $18.16$ on FLUX.2-klein-base-4B without guidance and applies even when pre-training uses no label dropout.
These results suggest that pre-trained Diffusion Transformers already compute the semantic features needed to replace CFG, and one linear layer suffices to use them.

\end{abstract}

\section{Introduction}
\label{sec:intro}

\begin{figure}[!t]
  \centering
  \includegraphics[width=0.97\columnwidth]{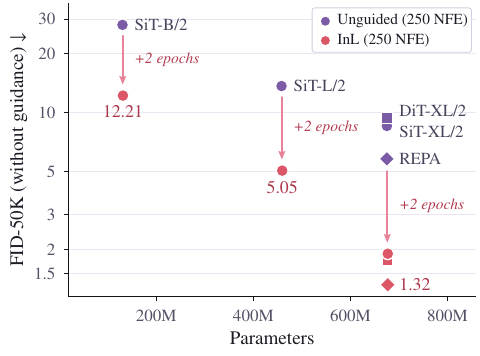}
  \vspace{-1.2mm}
  \caption{\textbf{ImageNet-256 generation without guidance.} Adding one input linear layer (\method) to a frozen Diffusion Transformer lowers unguided FID across model sizes, scales with capacity, and reaches $1.32$ FID on REPA-SiT-XL/2 in $2$ post-training epochs.}
  \label{fig:teaser}
  \vspace{-1.2mm}
\end{figure}

\begin{figure*}[t]
  \centering
  \includegraphics[width=0.99\textwidth]{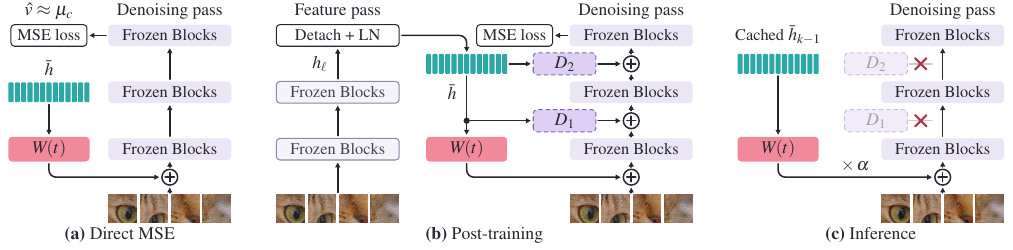}
  \vspace{-1.0mm}
  \caption{\textbf{Eliminating Classifier-Free Guidance with one input linear layer (\method).} \textbf{(a)} Direct MSE post-training of $W(t)$ holds the prediction $\hat{v}$ near the conditional mean $\mu_c$. \textbf{(b)} Post-training $W(t)$ extracts normalized deep features $\bar{h} = \mathrm{LN}(h_\ell)$ without gradients and pairs $W(t)$ with two temporary upper-half shortcuts $(D_1, D_2)$. \textbf{(c)} Inference removes $(D_1, D_2)$ so $W(t)$ feeds scaled previous-step features $\alpha W(t)\bar{h}_{k-1}$ to the input without guidance.}
  \label{fig:overview}
  \vspace{-1.0mm}
\end{figure*}

Modern Diffusion Transformers such as DiT~\citep{peebles2023scalable}, SiT~\citep{ma2024sit}, REPA~\citep{yu2025repa}, and FLUX~\citep{flux2024,bfl2026flux2} depend on Classifier-Free Guidance (CFG)~\citep{ho2022classifier} for high-quality generation.
Without guidance, pre-trained models optimized with denoising mean squared error (MSE) predict conditional expectations at intermediate noise levels and produce blurry samples.
CFG improves visual fidelity and condition alignment by contrasting conditional and unconditional forward passes at every step, which doubles function evaluations (NFE) and latency (\cref{tab:main_imagenet}).
Recent efforts to eliminate guidance introduce substantial extra machinery.
Prior methods either distill a guided teacher~\citep{meng2023distillation,agd2025}, train or fine-tune backbone weights with modified objectives~\citep{chen2025visual,tang2025diffusion,hur2026scale}, add auxiliary heads or iterative correctors~\citep{zhou2026internal,fu2026ssg,ahn2026correction}, or attach multi-block Transformer projectors with LoRA~\citep{gilo2026fwdit}.
We strip these additions away and ask a minimal question.
If both the pre-trained Diffusion Transformer and its original denoising MSE loss are left unchanged, can a single linear layer eliminate CFG?

We show that the answer is yes.
Even when unguided samples appear blurry, pre-trained Diffusion Transformers already encode discriminative semantic features in their deep blocks~\citep{xiang2023denoising,yu2025repa}.
In a standard forward pass, early blocks must process noisy local patches before these high-level semantics emerge, yet all residual blocks share a common $d$-dimensional feature space.
Placing one input linear layer $W(t)$, denoted \method, before the first block feeds normalized deep features to the input so every self-attention block refines spatial layout and condition alignment with global semantic context.
Training $W(t)$ directly with denoising MSE stalls near the blurry conditional mean $\mu_c$ (\cref{fig:overview}a, \cref{sec:mse_conflict}), because MSE is uniquely minimized at $\mu_c$ and penalizes any net deviation from it~\citep{backour2026variance}.
To post-train $W(t)$ on the frozen model under its original MSE loss, we pair $W(t)$ with two zero-initialized linear layers $(D_1, D_2)$ as temporary shortcuts in the upper half of the network (\cref{fig:overview}b).
Because $W(t)$ injects deep features into the first block, its update passes through every self-attention block to refine spatial layout and semantic alignment.
Meanwhile, $(D_1, D_2)$ enter only in the upper half and learn an opposing output update that keeps the combined training prediction close to $\mu_c$.
At inference, we discard $(D_1, D_2)$ and keep only $W(t)$ (\cref{fig:overview}c), so the output update from $W(t)$ takes effect without guidance.
This mechanism also explains why keeping the backbone frozen outperforms parameter-efficient fine-tuning such as LoRA~\citep{hu2022lora}, where trainable weights likewise oppose $W(t)$ under MSE but cannot be removed at inference (\cref{tab:abl_freeze}).

Extracting current-step deep features would require an extra forward pass, yet normalized deep features vary little across adjacent steps (cosine similarity $\approx 1$).
\method therefore caches previous-step features to run $N$-step sampling in $N$ NFE, which halves inference compute relative to CFG and nearly matches unguided latency (\cref{tab:main_imagenet,tab:reuse_main}).

We evaluate \method across five frozen ImageNet-256 Diffusion Transformers ($130\text{M}$--$675\text{M}$ parameters, \cref{fig:teaser,tab:main_imagenet}).
After $2$ epochs of post-training, \method scales with model capacity, surpasses $500$-NFE CFG in $250$ NFE on DiT-XL/2 ($1.76$ FID) and SiT-XL/2 ($1.90$ FID), and reaches $1.32$ FID on REPA-SiT-XL/2.
On FLUX.2-klein-base-4B~\citep{bfl2026flux2}, \method post-trained on $74\text{K}$ web images lowers zero-shot MS-COCO FID from $23.20$ to $18.16$ and improves prompt alignment without guidance (\cref{sec:exp_t2i}).
Finally, \method substantially improves generation even when pre-training uses no label dropout or unconditional branch, which shows that the signal replacing CFG comes from conditional features rather than dropout (\cref{sec:discussion}).

Our main contributions are summarized as follows:
\begin{itemize}
  \setlength{\leftmargini}{1.25em}
  \setlength{\itemsep}{1.5pt}
  \setlength{\parskip}{0pt}
  \item We introduce \method, a single input linear layer on a frozen Diffusion Transformer that eliminates CFG under the unchanged denoising MSE loss.
  \item We analyze why training this input layer directly with MSE stalls near $\mu_c$, and resolve this conflict with two temporary upper-half linear shortcuts that are removed at inference.
  \item We show that \method scales from $130\text{M}$ to $675\text{M}$ ImageNet models at half the compute of CFG, improves zero-shot generation on FLUX.2-klein-base-4B, and applies even when pre-training uses no label dropout.
\end{itemize}

\section{Background}\label{sec:prelim}\label{sec:prelim_cfg}

Diffusion and flow-matching models~\citep{ho2020ddpm,lipman2023flow,liu2023flow} generate images conditioned on $y$ by iteratively denoising Gaussian noise from $t = 0$ to clean data at $t = 1$ over $N$ steps.
At timestep $t \in [0, 1]$, an $L$-block Diffusion Transformer $v_{\theta_0}$~\citep{peebles2023scalable,ma2024sit} embeds the noisy latent $x_t$~\citep{rombach2022high} into $T$ patch tokens $h_0 = e(x_t) \in \mathbb{R}^{T \times d}$~\citep{dosovitskiy2021image} and updates them through pre-norm residual blocks:
\begin{equation}\label{eq:dit_stream}
  h_j = h_{j-1} + F_j(h_{j-1}, t, y), \qquad j = 1, \dots, L,
\end{equation}
before a final output head predicts $v_{\theta_0}(x_t, t, y)$.
Because every block adds its residual in $\mathbb{R}^{T \times d}$, all layers share a common $d$-dimensional representation space.

Pre-training minimizes the denoising mean squared error (MSE) $\mathbb{E}\|v_{\theta_0}(x_t, t, y) - v^*\|_2^2$ against the target $v^*$ (flow velocity or noise $\epsilon$), whose unique minimum is the conditional expectation $\mu_c(x_t, t, y) = \mathbb{E}[v^* \mid x_t, t, y]$.
At intermediate noise levels, this conditional average over plausible continuations produces blurry unguided samples.
Classifier-Free Guidance (CFG)~\citep{ho2022classifier} trains an unconditional branch ($\varnothing$) via label or text dropout.
Writing $v_c = v_{\theta_0}(x_t, t, y)$ and $v_\varnothing = v_{\theta_0}(x_t, t, \varnothing)$ for the conditional and unconditional predictions, CFG extrapolates along $v_c - v_\varnothing$ with weight $w > 1$:
\begin{equation}\label{eq:cfg}
  v_{\text{CFG}}(x_t, t, y) = v_c + (w - 1)\big(v_c - v_\varnothing\big).
\end{equation}
Evaluating both branches at every step costs $2N$ function evaluations (NFE).

\section{Input Linear Layer (\method)}\label{sec:method}

\subsection{Architecture}\label{sec:arch}

\paragraph{Why one linear projection at the input.}
Deep blocks of pre-trained Diffusion Transformers form class- and prompt-discriminative semantic representations~\citep{baranchuk2022label,kwon2023diffusion,xiang2023denoising,yu2025repa}, even at noise levels where early blocks still process noisy local patches without global semantic structure.
Predicting a guidance offset at the output would instead require an external CFG teacher $v_c - v_\varnothing$ or auxiliary heads, and would bypass all spatial self-attention blocks.
Because pre-norm residual blocks share a $d$-dimensional space (\cref{eq:dit_stream}), a linear projection of deep features back to $h_0$ supplies semantic context at the first block so every self-attention layer refines spatial layout and condition alignment.
Probing normalized deep features against $v_c - v_\varnothing$ shows that a single bias-free linear layer matches a two-layer SiLU MLP and exceeds a one-block Transformer (\cref{tab:abl_readout}, \cref{app:eval_protocol}).

\begin{table}[!t]
\caption{\textbf{Probing deep features against the CFG direction.} Mean cosine similarity between predicted updates from normalized block-$22$ features and $v_c - v_\varnothing$ on ImageNet-256 at $t = 0.20$.}
\label{tab:abl_readout}
\vskip 0.03in
\centering
\footnotesize
\setlength{\tabcolsep}{2.4pt}
\renewcommand{\arraystretch}{1.03}
\begin{tabular}{lccc}
\toprule
probe architecture & DiT-XL/2 & SiT-XL/2 & REPA-SiT-XL/2 \\
\midrule
one-block Transformer & 0.513 & 0.569 & 0.633 \\
two-layer SiLU MLP & 0.628 & \textbf{0.581} & \textbf{0.649} \\
\rowcolor{gray!10}
linear probe & \textbf{0.636} & 0.570 & 0.638 \\
\bottomrule
\end{tabular}
\vspace{-1.0mm}
\end{table}

\paragraph{Formulation.}
On a frozen $L$-block Diffusion Transformer, let $\bar{h} = \mathrm{LN}(h_\ell) \in \mathbb{R}^{T \times d}$ denote hidden states from block $\ell < L$ after parameter-free channel LayerNorm~\citep{ba2016layer}.
Any matrix $M \in \mathbb{R}^{d \times d}$ acts token-wise on $\mathbb{R}^{T \times d}$, and $W(t) \in \mathbb{R}^{d \times d}$ is a bias-free input linear layer.
Because normalized deep features vary negligibly across adjacent steps (\cref{sec:exp_ablation}), we avoid an extra current-step feature pass by caching features along the sampling schedule $\{t_k\}_{k=1}^N$.
Writing $x_{t_k}$ and $h_{k,j}$ for step-$k$ latents and block-$j$ states, \method reuses $\bar{h}_{k-1} = \mathrm{LN}(h_{k-1,\ell})$ with $\bar{h}_0 = \mathbf{0}$ (\cref{fig:overview}c):
\begin{equation}\label{eq:simguide_infer}
  h_{k,0} = e(x_{t_k}) + \alpha\, W(t_k)\,\bar{h}_{k-1},
\end{equation}
where $\alpha \ge 0$ scales the feedback strength at inference ($\alpha = 0$ recovers the frozen model).
Setting $\bar{h}_0 = \mathbf{0}$ at step $1$ evaluates the unmodified pre-trained model without an extra first-step pass, so $N$-step sampling takes $N$ NFE.
To adjust feedback across noise levels, we modulate input and output channels of $W \in \mathbb{R}^{d \times d}$ by timestep:
\begin{equation}\label{eq:w_tmod}
  W(t) = \operatorname{diag}\!\big(\mathbf{1} + s(t)\big)\, W\, \operatorname{diag}\!\big(\mathbf{1} + g(t)\big),
\end{equation}
where a lightweight bottleneck MLP predicts $(g(t), s(t)) \in \mathbb{R}^d \times \mathbb{R}^d$ from $t_{\text{emb}}$ (\cref{app:hparams}).
On any fixed schedule $\{t_k\}_{k=1}^N$, $(g(t_k), s(t_k))$ can fold into $W(t_k)$ offline so each step evaluates one $d \times d$ input matrix.

\subsection{Why Naive MSE Post-Training Fails}\label{sec:motivation}\label{sec:mse_conflict}

Given $\bar{h}$ from a frozen pass on $(x_t, t, y)$, let $\hat{v}$ denote the prediction from modified input $h_0 = e(x_t) + W(t)\bar{h}$.
Minimizing the denoising MSE $\mathbb{E}\|\hat{v} - v^*\|_2^2$ directly on $W(t)$ yields limited gains and stalls far short of CFG (\cref{fig:overview}a, \cref{sec:exp_ablation}), because lowering regression error and improving perceptual fidelity act in opposite directions~\citep{backour2026variance}.
By conditional expectation, the denoising MSE decomposes as
\begin{equation}\label{eq:mse_decomp_main}
  \mathbb{E}\big\|\hat{v} - v^*\big\|_2^2 = \mathbb{E}\big\|\hat{v} - \mu_c\big\|_2^2 + \mathbb{E}\big\|\mu_c - v^*\big\|_2^2,
\end{equation}
which is uniquely minimized at $\mu_c$ and penalizes any net deviation from $\mu_c$.
Any update with MSE below the frozen prediction $v_{\theta_0}$ satisfies $(\mathbb{E}\|\hat{v} - v_{\theta_0}\|_2^2)^{1/2} < 2(\mathbb{E}\|\mu_c - v_{\theta_0}\|_2^2)^{1/2}$, which bounds its norm near $v_{\theta_0}$ and yields weak alignment with CFG (\cref{app:math}).

\begin{algorithm}[t]
\caption{\method post-training and sampling pseudocode.}
\label{alg:simguide}
\begin{lstlisting}[style=pycode]
# run(h, t, y, a, b): frozen blocks a+1..b
# W(t, h_bar): time-modulated d x d input linear layer
# D1, D2:      temporary d x d linear layers at l1, l
def train_step(x_t, t, y, v_gt):        # post-training
    with torch.no_grad():               # feature pass
        h_bar = ln(run(embed(x_t), t, y, 0, l))
    h = embed(x_t) + W(t, h_bar)        # InL input layer
    h = run(h, t, y, 0, l1) + D1(h_bar) # shortcut 1
    h = run(h, t, y, l1, l) + D2(h_bar) # shortcut 2
    v = head(run(h, t, y, l, L), t, y)
    return mse_loss(v, v_gt)            # 0% dropout

def sample(z, y, grid, alpha):          # inference w/o CFG
    x, h_bar = z, 0                     # D1, D2 removed
    for t, t_next in grid:              # N steps = N NFE
        h_l = run(embed(x) + alpha * W(t, h_bar),
                  t, y, 0, l)
        v = head(run(h_l, t, y, l, L), t, y)
        x, h_bar = solver_step(x, v, t, t_next), ln(h_l)
    return x
\end{lstlisting}
\end{algorithm}

\subsection{Post-Training with Temporary Shortcuts}\label{sec:shortcuts}

\paragraph{Training objective.}
Escaping the MSE minimum near $v_{\theta_0}$ requires an asymmetry between the training and inference forward passes.
We create this asymmetry under the original denoising MSE by attaching two bias-free linear layers $D_1, D_2 \in \mathbb{R}^{d \times d}$ as temporary shortcuts at upper-half blocks $\ell_1 < \ell$ (\cref{fig:overview}b, \cref{alg:simguide}).
We zero-initialize $W$, the modulation output layer of $W(t)$, and $(D_1, D_2)$ so training starts at $v_{\theta_0}$.
On each tuple $(x_t, t, y, v^*)$ sampled with $0\%$ condition dropout, a no-grad pass through blocks $1,\dots,\ell$ extracts $\bar{h} = \mathrm{LN}(\mathrm{sg}(h_\ell))$.
Let $v(s_D)$ denote the denoising output from $h_0 = e(x_t) + W(t)\bar{h}$ with shortcuts $s_D D_1\bar{h}$ and $s_D D_2\bar{h}$ at blocks $(\ell_1, \ell)$ for $s_D \in [0, 1]$.
During post-training, we set $s_D = 1$ and minimize the unchanged denoising loss (\cref{app:hparams}):
\begin{equation}\label{eq:train_loss}
  \min_{W(\cdot),\, D_1,\, D_2}\mathbb{E}\big\|v(1) - v^*\big\|_2^2.
\end{equation}
Inference discards $(D_1, D_2)$ ($s_D = 0$, \cref{fig:overview}c) and evaluates $v(0)$ with cached $\bar{h}_{k-1}$ and scale $\alpha$ (\cref{eq:simguide_infer}).

\paragraph{Why removing shortcuts works.}
On input $(x_t, t, y)$, write $v_{\theta_0} = v_c$ for the frozen prediction and $r = \mu_c - v_{\theta_0}$ for its residual toward the conditional mean.
Let $\Delta_W$ and $\Delta_D = \Delta_{D_1} + \Delta_{D_2}$ denote the output updates induced by $W(t)$ and $(D_1, D_2)$.
By \cref{eq:mse_decomp_main}, a first-order expansion around $v_{\theta_0}$ minimizes $\mathbb{E}\|\Delta_W + \Delta_D - r\|_2^2$ (\cref{app:math_proj}), and optimality in $(D_1, D_2)$ gives $\mathbb{E}[\Delta_D^{*\top}(\Delta_W^* + \Delta_D^* - r)] = 0$.
Because $W(t)$ injects deep features at $h_0$ and traverses all $L$ self-attention blocks, $\Delta_W^*$ captures most of the predictable signal in $r$ and carries a non-zero projection onto the upper-half shortcut subspace.
Whenever $r$ has smaller projection onto this upper-half subspace than $\Delta_W^*$ (\cref{app:math_proj}), $\Delta_D^* \neq \mathbf{0}$ satisfies $\mathbb{E}[\Delta_D^{*\top} r] < \mathbb{E}\|\Delta_D^*\|_2^2$, and rearranging the optimality condition yields
\begin{equation}\label{eq:opposing_shift}
  \mathbb{E}[\Delta_W^{*\top}\Delta_D^*] = -\mathbb{E}\|\Delta_D^*\|_2^2 + \mathbb{E}[\Delta_D^{*\top} r] < 0.
\end{equation}
During training ($s_D = 1$), $(D_1, D_2)$ oppose $\Delta_W^*$ so $v(1) \approx v_{\theta_0} + \Delta_W^* + \Delta_D^*$ stays near $v_{\theta_0}$ as $\Delta_W^*$ aligns with $v_c - v_\varnothing$ (\cref{fig:curves}c).
Removing $(D_1, D_2)$ at inference ($s_D = 0$) drops $\Delta_D^*$ and lets $\Delta_W^*$ act on its own (\cref{sec:analysis}).
Unfreezing $\theta_0$ via LoRA~\citep{hu2022lora} or DiffFit~\citep{xie2023difffit} introduces non-removable weights that oppose $\Delta_W^*$ during training and remain active at inference (\cref{tab:abl_freeze}).

\section{Experiments}
\label{sec:exp}

\subsection{ImageNet-256 Generation}
\label{sec:exp_imagenet}

\begin{table*}[!t]
\caption{\textbf{ImageNet $256\times 256$ generation across model sizes and prior methods.} \texttt{train.\ params} counts all parameters optimized during training, including temporary shortcuts, discriminators, alignment heads, or jointly trained VAEs. \texttt{infer.\ params} counts inference backbone parameters ($+0.9\text{--}1.8\text{M}$ for \method), and $^\ast$ marks FLOP-equivalent NFE (\cref{app:eval_protocol}). Gray rows denote guided, $1000$-NFE, or $>680\text{M}$-parameter baselines, and bold marks the best guidance-free result per backbone ($\le 250$ NFE).}
\label{tab:main_imagenet}\label{tab:family_scaling}
\vskip 0.02in
\centering
\footnotesize
\setlength{\tabcolsep}{1.78pt}
\renewcommand{\arraystretch}{1.01}
\begin{tabular}{lcccccccccc}
\toprule
method & train\,ep. & train.\,params & infer.\,params & NFE & FID\,$\downarrow$ & sFID\,$\downarrow$ & IS\,$\uparrow$ & Prec.\,$\uparrow$ & Rec.\,$\uparrow$ & $\text{FD}_{\text{DINOv2}}$\,$\downarrow$ \\
\midrule
\multicolumn{11}{l}{\textit{SiT-B/2~\citep{ma2024sit} (\texttt{sd-vae-ft-ema})}} \\
\textcolor{black!52}{CFG ($w{=}1.5$)} & \textcolor{black!52}{0} & \textcolor{black!52}{0.0M} & \textcolor{black!52}{130M} & \textcolor{black!52}{500} & \textcolor{black!52}{9.79} & \textcolor{black!52}{5.01} & \textcolor{black!52}{123.2} & \textcolor{black!52}{0.74} & \textcolor{black!52}{0.55} & \textcolor{black!52}{418.8} \\
Unguided & 0 & 0.0M & 130M & 250 & 28.06 & 6.39 & 54.0 & 0.57 & \textbf{0.65} & 640.3 \\
\rowcolor{gray!10}
\method & +2.0 & 2.1M & 131M & 250 & \textbf{12.21} & \textbf{6.08} & \textbf{93.5} & \textbf{0.69} & 0.58 & \textbf{381.4} \\
\midrule
\multicolumn{11}{l}{\textit{SiT-L/2~\citep{ma2024sit} (\texttt{sd-vae-ft-ema})}} \\
\textcolor{black!52}{CFG ($w{=}1.5$)} & \textcolor{black!52}{0} & \textcolor{black!52}{0.0M} & \textcolor{black!52}{458M} & \textcolor{black!52}{500} & \textcolor{black!52}{3.54} & \textcolor{black!52}{4.60} & \textcolor{black!52}{204.7} & \textcolor{black!52}{0.82} & \textcolor{black!52}{0.54} & \textcolor{black!52}{183.1} \\
Unguided & 0 & 0.0M & 458M & 250 & 13.66 & \textbf{5.19} & 91.8 & 0.66 & \textbf{0.65} & 360.2 \\
\rowcolor{gray!10}
\method & +2.0 & 3.5M & 460M & 250 & \textbf{5.05} & 5.93 & \textbf{162.5} & \textbf{0.78} & 0.55 & \textbf{157.3} \\
\midrule
\multicolumn{11}{l}{\textit{DiT-XL/2~\citep{peebles2023scalable} (\texttt{sd-vae-ft-ema})}} \\
\textcolor{black!52}{CFG ($w{=}1.5$)} & \textcolor{black!52}{0} & \textcolor{black!52}{0.0M} & \textcolor{black!52}{675M} & \textcolor{black!52}{500} & \textcolor{black!52}{2.16} & \textcolor{black!52}{4.59} & \textcolor{black!52}{279.4} & \textcolor{black!52}{0.83} & \textcolor{black!52}{0.58} & \textcolor{black!52}{74.4} \\
\textcolor{black!52}{TaylorSeer (CFG)~\citep{liu2025taylorseer}} & \textcolor{black!52}{0} & \textcolor{black!52}{0.0M} & \textcolor{black!52}{675M} & \textcolor{black!52}{36$^\ast$} & \textcolor{black!52}{2.34} & \textcolor{black!52}{4.69} & \textcolor{black!52}{238.4} & \textcolor{black!52}{--} & \textcolor{black!52}{--} & \textcolor{black!52}{--} \\
\textcolor{black!52}{Model-Guidance~\citep{tang2025diffusion}} & \textcolor{black!52}{1400} & \textcolor{black!52}{674.8M} & \textcolor{black!52}{675M} & \textcolor{black!52}{1000} & \textcolor{black!52}{2.03} & \textcolor{black!52}{4.36} & \textcolor{black!52}{292.1} & \textcolor{black!52}{0.81} & \textcolor{black!52}{0.66} & \textcolor{black!52}{--} \\
\textcolor{black!52}{fwDiT ($6$-block + LoRA)~\citep{gilo2026fwdit}} & \textcolor{black!52}{+1.6} & \textcolor{black!52}{161.3M} & \textcolor{black!52}{820M} & \textcolor{black!52}{250$^\ast$} & \textcolor{black!52}{1.86} & \textcolor{black!52}{3.87} & \textcolor{black!52}{213.5} & \textcolor{black!52}{0.78} & \textcolor{black!52}{0.63} & \textcolor{black!52}{68.4} \\
Unguided & 0 & 0.0M & 675M & 250 & 9.36 & 6.79 & 124.1 & 0.67 & \textbf{0.67} & 205.6 \\
GFT~\citep{chen2025visual} & +28 & 675.0M & 675M & 50 & 1.99 & -- & 266.6 & \textbf{0.81} & 0.60 & -- \\
SCALE~\citep{hur2026scale} & $<$+70 & 674.8M & 675M & 50 & 1.87 & -- & \textbf{268.0} & \textbf{0.81} & 0.60 & -- \\
\rowcolor{gray!10}
\method & +2.0 & 4.4M & 677M & 250 & \textbf{1.76} & \textbf{3.96} & 220.3 & 0.77 & 0.64 & \textbf{64.0} \\
\midrule
\multicolumn{11}{l}{\textit{SiT-XL/2~\citep{ma2024sit} (\texttt{sd-vae-ft-ema})}} \\
\textcolor{black!52}{CFG ($w{=}1.5$)} & \textcolor{black!52}{0} & \textcolor{black!52}{0.0M} & \textcolor{black!52}{675M} & \textcolor{black!52}{500} & \textcolor{black!52}{1.96} & \textcolor{black!52}{4.47} & \textcolor{black!52}{270.6} & \textcolor{black!52}{0.82} & \textcolor{black!52}{0.59} & \textcolor{black!52}{90.1} \\
\textcolor{black!52}{CFG-Zero*~\citep{fan2025cfgzero}} & \textcolor{black!52}{0} & \textcolor{black!52}{0.0M} & \textcolor{black!52}{675M} & \textcolor{black!52}{500} & \textcolor{black!52}{2.10} & \textcolor{black!52}{4.59} & \textcolor{black!52}{258.9} & \textcolor{black!52}{0.80} & \textcolor{black!52}{0.61} & \textcolor{black!52}{--} \\
\textcolor{black!52}{fwDiT ($6$-block + LoRA)~\citep{gilo2026fwdit}} & \textcolor{black!52}{+2.0} & \textcolor{black!52}{161.3M} & \textcolor{black!52}{820M} & \textcolor{black!52}{250$^\ast$} & \textcolor{black!52}{1.70} & \textcolor{black!52}{4.08} & \textcolor{black!52}{229.5} & \textcolor{black!52}{0.78} & \textcolor{black!52}{0.63} & \textcolor{black!52}{74.5} \\
Unguided & 0 & 0.0M & 675M & 250 & 8.54 & 6.19 & 131.8 & 0.69 & 0.67 & 225.2 \\
CAFM~\citep{lin2026cafm} & +10 & 1347.0M & 675M & 250 & 3.63 & 4.72 & 178.1 & 0.71 & \textbf{0.69} & -- \\
MeanFlow-XL/2+~\citep{geng2025meanflow} & 1000 & 676.4M & 676M & 2 & 2.20 & -- & -- & -- & -- & -- \\
\rowcolor{gray!10}
\method & +2.0 & 4.4M & 677M & 250 & \textbf{1.90} & \textbf{4.09} & \textbf{233.4} & \textbf{0.80} & 0.61 & \textbf{80.4} \\
\midrule
\multicolumn{11}{l}{\textit{REPA-SiT-XL/2~\citep{yu2025repa} and representation-aligned XL/2 models}} \\
\textcolor{black!52}{Interval CFG~\citep{kynkaanniemi2024applying}} & \textcolor{black!52}{0} & \textcolor{black!52}{0.0M} & \textcolor{black!52}{675M} & \textcolor{black!52}{422} & \textcolor{black!52}{1.30} & \textcolor{black!52}{4.62} & \textcolor{black!52}{307.1} & \textcolor{black!52}{0.79} & \textcolor{black!52}{0.65} & \textcolor{black!52}{53.8} \\
\textcolor{black!52}{RAE ($\text{DiT}^{\text{DH}}$)~\citep{zheng2026rae}} & \textcolor{black!52}{800} & \textcolor{black!52}{838.4M} & \textcolor{black!52}{839M} & \textcolor{black!52}{50} & \textcolor{black!52}{1.51} & \textcolor{black!52}{--} & \textcolor{black!52}{242.9} & \textcolor{black!52}{0.79} & \textcolor{black!52}{0.63} & \textcolor{black!52}{--} \\
\textcolor{black!52}{fwDiT ($6$-block + LoRA)~\citep{gilo2026fwdit}} & \textcolor{black!52}{+2.4} & \textcolor{black!52}{161.3M} & \textcolor{black!52}{820M} & \textcolor{black!52}{250$^\ast$} & \textcolor{black!52}{1.24} & \textcolor{black!52}{4.15} & \textcolor{black!52}{263.6} & \textcolor{black!52}{0.79} & \textcolor{black!52}{0.66} & \textcolor{black!52}{39.1} \\
Unguided & 0 & 0.0M & 675M & 250 & 5.80 & 5.67 & 156.7 & 0.70 & \textbf{0.68} & 143.0 \\
REG~\citep{wu2025reg} & 800 & 684.7M & 677M & 250 & 1.80 & 4.59 & 230.8 & 0.77 & 0.66 & -- \\
REPA-E (e2e VAE)~\citep{leng2025repae} & 800 & 755.6M & 675M & 250 & 1.69 & 4.17 & 219.3 & 0.77 & 0.67 & -- \\
\rowcolor{gray!10}
\method & +2.0 & 4.4M & 677M & 250 & \textbf{1.32} & \textbf{4.04} & \textbf{252.5} & \textbf{0.78} & 0.66 & \textbf{46.5} \\
\bottomrule
\end{tabular}
\vspace{-1.0mm}
\end{table*}

\paragraph{Experimental setup.}
We post-train \method on ImageNet-1K~\citep{deng2009imagenet} ($256\times 256$) with frozen backbone weights using the pre-training denoising loss, AdamW~\citep{loshchilov2019decoupled}, and EMA for $2$ epochs ($10\text{K}$ steps, $33\text{--}44$ minutes on four H100 GPUs for XL/2).
Deep features come from three-quarters depth with upper-half temporary shortcuts ($\ell = 22$ and shortcuts $(16, 22)$ on $28$-block XL/2, \cref{app:hparams}), which are discarded at inference.
We evaluate $50{,}000$ fixed-seed unguided samples ($250$-step DDPM on DiT-XL/2 and $250$-step SDE on SiT and REPA) with ADM metrics~\citep{salimans2016improved,heusel2017gans,kynkaanniemi2019improved,nash2021generating}, $\text{FD}_{\text{DINOv2}}$~\citep{stein2023exposing,oquab2024dinov2}, and H100 latency (\cref{app:details}).

\paragraph{Scaling across model sizes.}
In \cref{tab:main_imagenet}, \method improves substantially over unguided sampling from $130\text{M}$ to $675\text{M}$ parameters and scales strongly with backbone capacity (\cref{fig:teaser}).
On narrower $130\text{M}$ and $458\text{M}$ models, \method approaches $2\times$-NFE CFG.
At $675\text{M}$ parameters, $250$-NFE \method surpasses $500$-NFE CFG on DiT-XL/2 ($1.76$ vs.\ $2.16$ FID) and SiT-XL/2 ($1.90$ vs.\ $1.96$), and reaches $1.32$ FID on REPA-SiT-XL/2 (\cref{fig:app_imagenet_gallery}) vs.\ $1.30$ for $422$-NFE Interval CFG~\citep{kynkaanniemi2024applying}.
Across all five backbones, \method improves Recall and $\text{FD}_{\text{DINOv2}}$ over CFG at nearly unguided H100 latency ($143\text{--}145$ vs.\ $140\text{--}143$~ms/img on XL/2, \cref{app:full_tables}).

\paragraph{Comparison with prior methods.}
Prior guidance-free baselines train or fine-tune all backbone weights for tens to over a thousand epochs~\citep{chen2025visual,frans2025shortcut,geng2025meanflow,wang2025diffuse,wu2025reg,leng2025repae,tang2025diffusion,hur2026scale,lin2026cafm,zheng2026rae}, yet $2$-epoch \method achieves lower $250$-NFE FID across all three XL/2 families (\cref{tab:main_imagenet}).
Concurrent fwDiT~\citep{gilo2026fwdit} adds a $6$-block projector and backbone LoRA ($820\text{M}$ parameters, \cref{app:eval_protocol}) to reach lower FID on SiT-XL/2 and REPA-SiT-XL/2, and \method ($677\text{M}$) achieves lower FID on DiT-XL/2 ($1.76$ vs.\ $1.86$).

\subsection{Text-to-Image Generation}
\label{sec:exp_t2i}

\begin{figure*}[!t]
\centering
\includegraphics[width=0.98\textwidth]{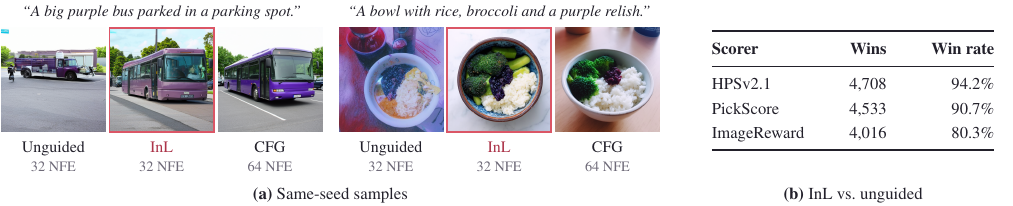}
\vspace{-1.0mm}
\caption{\textbf{Qualitative comparison and win rates on FLUX.2-klein-base-4B.} \textbf{(a)} Same-seed MS-COCO \texttt{val2017} samples for unguided sampling, \method ($\alpha = 0.65$), and CFG ($w = 4.0$). \textbf{(b)} Paired win rates of \method ($\alpha = 0.65$) over unguided sampling across $5{,}000$ prompts.}
\label{fig:t2i_qual}
\vspace{-1.0mm}
\end{figure*}

\paragraph{Zero-shot MS-COCO generation.}
To test whether \method generalizes from ImageNet to large text-to-image architectures, we apply it to frozen FLUX.2-klein-base-4B~\citep{bfl2026flux2} ($25$ Transformer blocks).
We extract deep image features at block~$20$ and attach temporary shortcuts at blocks $(14, 20)$ without modifying the text token stream.
We post-train \method on $74\text{K}$ CC12M images~\citep{changpinyo2021cc12m} at $0\%$ dropout (\cref{app:hparams}) and evaluate zero-shot on MS-COCO \texttt{val2017}~\citep{lin2014microsoft} (\cref{tab:t2i_flux2,fig:t2i_qual,fig:app_flux2_coco}).
Under the same setup, rank-$32$ LoRA fails to improve CLIP, PickScore, or ImageReward, and \method trained without shortcuts yields minor alignment and preference gains.
With temporary shortcuts removed at inference, $32$-step \method lowers FID from $23.20$ to $18.16$ ($\alpha = 0.35$), and $16$-step \method ($19.51$ FID) outperforms $32$-step unguided sampling in half the latency.
Keeping unscaled shortcuts active at inference ($\alpha = 0.50$) over-cancels the update from the input layer and degrades FID to $31.29$ (\cref{tab:app_flux2_dist}).

\begin{table*}[!t]
\caption{\textbf{Zero-shot text-to-image generation on FLUX.2-klein-base-4B~\citep{bfl2026flux2}.} We post-train \method on CC12M~\citep{changpinyo2021cc12m} with the $3.88\text{B}$ backbone frozen ($3.89\text{B}$ with \method) and evaluate without guidance at $512\times 512$ on MS-COCO \texttt{val2017}, GenEval, and DPG-Bench (\cref{app:full_tables}). Cost is relative to $32$-step unguided sampling. Gray rows denote real images, CFG, or distilled models, and bold marks the best guidance-free result.}
\label{tab:t2i_flux2}\label{tab:t2i_comp_main}
\vskip 0.03in
\centering
\footnotesize
\setlength{\tabcolsep}{2.5pt}
\renewcommand{\arraystretch}{1.02}
\begin{tabular}{lcccccccccc}
\toprule
method & steps / NFE & cost & FID $\downarrow$ & $\text{FD}_{\text{DINOv2}} \downarrow$ & Prec.\ $\uparrow$ & Rec.\ $\uparrow$ & CLIP $\uparrow$ & HPSv2.1 $\uparrow$ & GenEval $\uparrow$ & DPG $\uparrow$ \\
\midrule
\textcolor{black!52}{Real COCO \texttt{val2017} photos} & \textcolor{black!52}{--} & \textcolor{black!52}{--} & \textcolor{black!52}{--} & \textcolor{black!52}{--} & \textcolor{black!52}{--} & \textcolor{black!52}{--} & \textcolor{black!52}{--} & \textcolor{black!52}{24.74} & \textcolor{black!52}{--} & \textcolor{black!52}{--} \\
\textcolor{black!52}{FLUX.2-klein-4B ($4$-step distilled)} & \textcolor{black!52}{4 / 4} & \textcolor{black!52}{$0.15\times$} & \textcolor{black!52}{30.95} & \textcolor{black!52}{321.2} & \textcolor{black!52}{0.78} & \textcolor{black!52}{0.38} & \textcolor{black!52}{0.390} & \textcolor{black!52}{29.38} & \textcolor{black!52}{--} & \textcolor{black!52}{--} \\
\textcolor{black!52}{CFG ($w{=}4.0$, equal NFE)} & \textcolor{black!52}{16 / 32} & \textcolor{black!52}{$1.00\times$} & \textcolor{black!52}{27.65} & \textcolor{black!52}{295.6} & \textcolor{black!52}{0.72} & \textcolor{black!52}{0.44} & \textcolor{black!52}{0.382} & \textcolor{black!52}{28.00} & \textcolor{black!52}{--} & \textcolor{black!52}{--} \\
\textcolor{black!52}{CFG ($w{=}4.0$, equal steps)} & \textcolor{black!52}{32 / 64} & \textcolor{black!52}{$1.97\times$} & \textcolor{black!52}{27.09} & \textcolor{black!52}{291.5} & \textcolor{black!52}{0.73} & \textcolor{black!52}{0.45} & \textcolor{black!52}{0.382} & \textcolor{black!52}{28.26} & \textcolor{black!52}{0.748} & \textcolor{black!52}{85.35} \\
\midrule
Unguided ($w{=}1.0$) & 32 / 32 & $1.00\times$ & 23.20 & 341.6 & 0.52 & \textbf{0.68} & 0.339 & 21.20 & 0.390 & 76.52 \\
LoRA-$r32$ ($0\%$ drop, unmerged) & 32 / 32 & $1.34\times$ & 21.56 & 295.7 & 0.57 & 0.64 & 0.331 & 21.47 & 0.351 & 75.05 \\
\method (no shortcuts, $\alpha{=}0.50$) & 32 / 32 & $1.02\times$ & 20.16 & 279.8 & 0.61 & 0.63 & 0.342 & 22.48 & 0.397 & 77.29 \\
\rowcolor{gray!10}
\method ($16$ steps, $\alpha{=}0.50$) & 16 / 16 & $0.52\times$ & 19.51 & 241.9 & 0.69 & 0.55 & 0.356 & 24.57 & -- & -- \\
\rowcolor{gray!10}
\method ($\alpha{=}0.35$) & 32 / 32 & $1.01\times$ & \textbf{18.16} & 232.4 & 0.67 & 0.60 & 0.357 & 24.61 & -- & -- \\
\rowcolor{gray!10}
\method ($\alpha{=}0.50$) & 32 / 32 & $1.01\times$ & 19.10 & \textbf{229.5} & 0.71 & 0.56 & \textbf{0.358} & 25.37 & 0.530 & 80.71 \\
\rowcolor{gray!10}
\method ($\alpha{=}0.65$) & 32 / 32 & $1.01\times$ & 20.35 & 235.7 & \textbf{0.72} & 0.53 & \textbf{0.358} & \textbf{25.83} & \textbf{0.537} & \textbf{81.03} \\
\bottomrule
\end{tabular}
\vspace{-1.0mm}
\end{table*}

\paragraph{Preference scores on MS-COCO.}
Across all $5{,}000$ paired same-seed COCO prompts, \method outperforms unguided sampling on HPSv2.1, PickScore, and ImageReward~\citep{wu2023human,kirstain2023pick,xu2023imagereward} (\cref{fig:t2i_qual}b) and improves LAION Aesthetic score~\citep{schuhmann2022laion} (\cref{tab:app_flux2_dist}).
Strong CFG and $4$-step distillation reach higher CLIP~\citep{radford2021learning,fang2024dfn} and stylized preference scores at the expense of lower Recall and higher FID (\cref{tab:t2i_flux2}).
\method matches real MS-COCO HSV saturation ($0.319$ vs.\ $0.317$ at $\alpha = 0.35$), unlike CFG oversaturation ($0.369$) and $4$-step distillation clipping (\cref{tab:app_coco_color,fig:app_flux2_coco}).

\paragraph{Compositional prompt alignment.}
Evaluated zero-shot in $32$ steps on GenEval~\citep{ghosh2023geneval} and DPG-Bench~\citep{hu2024ella} (\cref{tab:t2i_flux2}), rank-$32$ LoRA falls below unguided sampling and \method without temporary shortcuts brings almost no gain.
With temporary shortcuts, \method ($\alpha = 0.65$) raises GenEval from $0.390$ to $0.537$ and DPG-Bench from $76.52$ to $81.03$ without guidance across object composition, counting, and spatial relations (\cref{tab:app_flux2_comp,fig:app_flux2_geneval,fig:app_flux2_dpg}).

\section{Analysis}
\label{sec:analysis}

\subsection{Ablations}
\label{sec:exp_ablation}

\begin{figure}[!t]
\centering
\includegraphics[width=0.92\columnwidth]{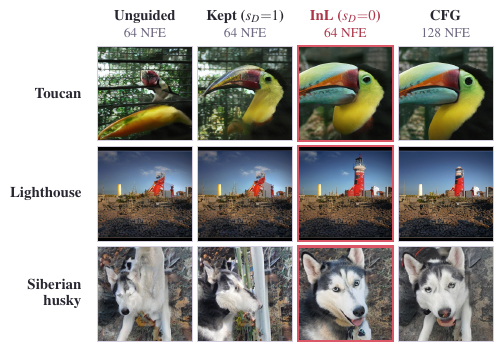}
\vspace{-1.0mm}
\caption{\textbf{Removing temporary shortcuts on SiT-XL/2.} Keeping shortcuts active over $64$ AB2 steps leaves same-seed objects blurry, and removing them restores geometry and detail without guidance.}
\label{fig:shortcut_qual}
\vspace{-1.0mm}
\end{figure}

\begin{figure*}[!t]
\centering
\includegraphics[width=0.98\textwidth]{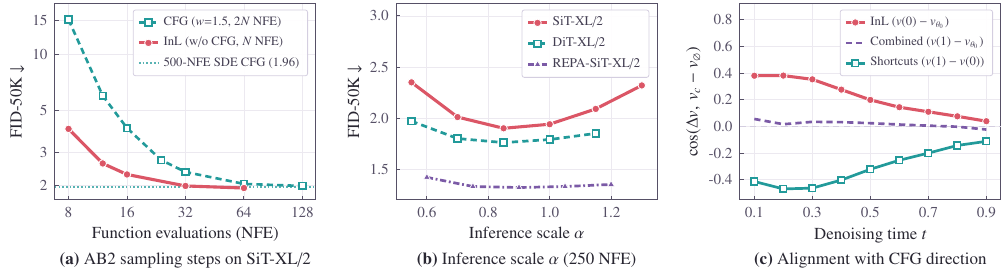}
\vspace{-1.0mm}
\caption{\textbf{Sampling steps, inference scale $\alpha$, and CFG alignment.} \textbf{(a)} AB2 FID-50K vs.\ NFE on SiT-XL/2, where $64$-NFE \method ($1.94$) beats $128$-NFE CFG ($1.99$) and the dotted $500$-NFE SDE CFG line ($1.96$). \textbf{(b)} FID-50K across $\alpha$ at $250$ NFE on three XL/2 models. \textbf{(c)} Cosine similarity with $v_c - v_\varnothing$ across $t$ on SiT-XL/2, where shortcuts oppose \method during training.}
\label{fig:curves}
\vspace{-1.0mm}
\end{figure*}

\paragraph{Temporary shortcuts.}
On SiT-XL/2 (\cref{tab:ablations}), post-training $W(t)$ directly with MSE without shortcuts stalls at $5.38$ FID (\cref{tab:abl_regime}).
Active shortcuts at inference ($4.90$ FID) leave objects blurry (\cref{fig:shortcut_qual,fig:app_qual_layout}), and removing them reaches $1.90$ FID.
Across all tested backbones, the shortcut update opposes the \method update with peak cosine similarity $-0.73$ to $-0.92$, and on ImageNet models \method aligns positively with $v_c - v_\varnothing$ (\cref{fig:curves}c, \cref{app:math}).

\paragraph{Shortcut placement.}
At the default scale ($\alpha = 0.85$), one late shortcut at block~$22$ already reaches $2.19$ FID on SiT-XL/2 (\cref{tab:abl_place}), and adding a second upper-half shortcut at block~$16$ stabilizes blocks $17\text{--}22$ to reach $1.90$ FID.
An early shortcut at block~$4$ worsens FID to $2.20$ because it traverses nearly the same self-attention blocks as $W(t)$ and cancels spatial refinement (\cref{app:math_proj}).

\begin{table*}[!t]
\caption{\textbf{Ablations on SiT-XL/2.} Default settings are marked in \colorbox{gray!10}{gray} ($250$-step SDE at $\alpha = 0.85$) and evaluate $s_D = 0$ unless noted. In (c), $\Delta\text{FD}_{\text{base}}$ measures base-backbone $\text{FD}_{\text{DINOv2}}$ drift at $\alpha = 0$ after post-training.}
\label{tab:ablations}
\vskip 0.03in
\centering
\scriptsize
\renewcommand{\arraystretch}{1.04}
\begin{subtable}[t]{109.0pt}
\caption{Temporary shortcuts}
\label{tab:abl_regime}
\centering
\setlength{\tabcolsep}{1.1pt}
\begin{tabular}{lcc}
\toprule
setting & FID $\downarrow$ & $\text{FD}_{\text{DINOv2}} \downarrow$ \\
\midrule
no shortcuts & 5.38 & 166.7 \\
kept ($s_D{=}1$) & 4.90 & 157.3 \\
half ($s_D{=}0.5$) & 2.25 & 106.3 \\
\rowcolor{gray!10}
removed ($s_D{=}0$) & \textbf{1.90} & \textbf{80.4} \\
\bottomrule
\end{tabular}
\end{subtable}\hfill
\begin{subtable}[t]{123.0pt}
\caption{Shortcut placement}
\label{tab:abl_place}
\centering
\setlength{\tabcolsep}{1.1pt}
\begin{tabular}{lcc}
\toprule
blocks $(\ell_1, \ell)$ & FID $\downarrow$ & $\text{FD}_{\text{DINOv2}} \downarrow$ \\
\midrule
none & 5.38 & 166.7 \\
early+late $(4, 22)$ & 2.20 & 101.1 \\
late only $(22)$ & 2.19 & 105.6 \\
\rowcolor{gray!10}
upper-half $(16, 22)$ & \textbf{1.90} & \textbf{80.4} \\
\bottomrule
\end{tabular}
\end{subtable}\hfill
\begin{subtable}[t]{151.0pt}
\caption{Backbone freezing vs.\ fine-tuning}
\label{tab:abl_freeze}
\centering
\setlength{\tabcolsep}{1.0pt}
\begin{tabular}{lccc}
\toprule
backbone & $\Delta\text{FD}_{\text{base}}$ & FID $\downarrow$ & $\text{FD}_{\text{DINOv2}} \downarrow$ \\
\midrule
LoRA-$r32$ + $W(t)$ & $+303.7$ & 2.22 & 103.2 \\
DiffFit + $W(t)$ & $+260.6$ & 2.02 & 97.9 \\
frozen + static $W$ & \textbf{0.0} & 2.06 & 87.0 \\
\rowcolor{gray!10}
frozen + $W(t)$ & \textbf{0.0} & \textbf{1.90} & \textbf{80.4} \\
\bottomrule
\end{tabular}
\end{subtable}\hfill
\begin{subtable}[t]{98.0pt}
\caption{Feature depth $\ell$}
\label{tab:abl_tap}
\centering
\setlength{\tabcolsep}{1.1pt}
\begin{tabular}{lcc}
\toprule
block $\ell$ & FID $\downarrow$ & $\text{FD}_{\text{DINOv2}} \downarrow$ \\
\midrule
unguided & 8.54 & 225.2 \\
mid ($\ell{=}16$) & 7.42 & 209.9 \\
last ($\ell{=}28$) & 2.28 & \textbf{64.7} \\
\rowcolor{gray!10}
late ($\ell{=}22$) & \textbf{1.90} & 80.4 \\
\bottomrule
\end{tabular}
\end{subtable}
\vspace{-1.0mm}
\end{table*}

\paragraph{Backbone freezing.}
When backbone adapters such as rank-$32$ LoRA~\citep{hu2022lora} or DiffFit~\citep{xie2023difffit} are trained alongside $W(t)$, their weights oppose $W(t)$ during MSE training and remain active at inference (\cref{tab:abl_freeze}).
These active weights degrade the base backbone ($\Delta\text{FD}_{\text{base}}$ of $+303.7$ and $+260.6$) and worsen FID to $2.22$ and $2.02$.
Freezing the backbone eliminates drift and reaches $2.06$ FID with static $W$ and $1.90$ with $W(t)$.

\paragraph{Feature depth.}
On unaligned SiT-XL/2, mid-depth features ($\ell = 16$) barely improve over unguided sampling and late block $22$ reaches $1.90$ FID (\cref{tab:abl_tap}).
Tapping the final block ($\ell = 28$) leaves no Transformer blocks after the second shortcut to refine spatial coherence ($2.28$ FID and $6.01$ vs.\ $4.09$ sFID).
Because REPA aligns block~$8$ with DINOv2 during pre-training, its block-$16$ features already reach $1.48$ FID (\cref{app:full_tables}).

\begin{table}[!t]
\caption{\textbf{Feature source per step on SiT-XL/2 ($250$ SDE steps).} We report forward calls (\texttt{passes}) at $\alpha = 0.85$ without guidance, where current-step extraction runs an extra block-$22$ pass per step.}
\label{tab:reuse_main}
\vskip 0.03in
\centering
\footnotesize
\setlength{\tabcolsep}{2.3pt}
\renewcommand{\arraystretch}{1.03}
\begin{tabular}{lcccc}
\toprule
feature source & passes & FID $\downarrow$ & IS $\uparrow$ & $\text{FD}_{\text{DINOv2}} \downarrow$ \\
\midrule
same-step (base feat.) & 500 & 2.20 & 211.2 & 100.6 \\
same-step (\method feat.) & 500 & 1.91 & 232.6 & \textbf{80.2} \\
previous-step + extra step $1$ & 251 & \textbf{1.88} & 232.8 & \textbf{80.2} \\
\rowcolor{gray!10}previous-step ($\bar{h}_0{=}\mathbf{0}$) & 250 & 1.90 & \textbf{233.4} & 80.4 \\
\bottomrule
\end{tabular}
\vspace{-1.0mm}
\end{table}

\paragraph{Previous-step feature reuse.}
Normalized deep features from consecutive SiT-XL/2 steps have $0.9998$ mean cosine similarity.
In \cref{tab:reuse_main}, current-step features from raw patch tokens already lower unguided FID from $8.54$ to $2.20$ without cross-step state.
Reusing cached previous-step features from \method-modulated passes reaches $1.90$ FID in $250$ passes ($250$ NFE) and matches an extra first-step pass ($1.88$ in $251$ passes) and current-step \method extraction ($1.91$ in $500$ passes).

\subsection{Sampling Properties}
\label{sec:analysis_behavior}

\paragraph{Sampling steps.}
One post-trained \method checkpoint transfers across Euler, AB2, and SDE solvers without retraining (\cref{tab:app_fewstep}).
Because each evaluation advances a full step, \method beats CFG across AB2 budgets on SiT-XL/2 (\cref{fig:curves}a).
It reaches $4.00$ vs.\ $15.22$ FID at $8$ NFE and $1.94$ at $64$ NFE vs.\ $1.99$ at $128$ NFE and $1.96$ for $500$-NFE SDE CFG.

\paragraph{Inference scale $\alpha$.}
Varying $\alpha$ adjusts fidelity and condition alignment without retraining across a broad FID minimum (\cref{fig:curves}b, \cref{fig:app_alpha_sweep}).
At $\alpha = 1$, \method reaches $1.78$ and $1.94$ FID on DiT-XL/2 and SiT-XL/2 (both below $500$-NFE CFG), and REPA-SiT-XL/2 stays at $1.32\text{--}1.33$ FID across $\alpha \in [0.75, 1.05]$.
Because LayerNorm bounds per-token feature norms, \method also reduces pixel clipping and retains higher Recall than strong CFG (\cref{tab:app_coco_color}).

\paragraph{Time modulation.}
Timestep channel modulation (\cref{eq:w_tmod}) lowers FID from $2.06$ to $1.90$ on SiT-XL/2 (\cref{tab:abl_freeze}) and from $1.67$ to $1.32$ on REPA-SiT-XL/2 (\cref{app:full_tables}).
Alignment between \method and $v_c - v_\varnothing$ peaks at noisy-to-intermediate steps ($t \in [0.1, 0.5]$) and decays as $t \to 1$ (\cref{fig:curves}c), so $W(t)$ adjusts feedback across noise levels without hand-tuned guidance intervals~\citep{kynkaanniemi2024applying}.

\section{Related Work}
\label{sec:related}

\paragraph{Guidance in Diffusion Transformers.}
Classifier Guidance~\citep{dhariwal2021diffusion} steers score-based sampling~\citep{song2021score} with classifier gradients, and Classifier-Free Guidance (CFG)~\citep{ho2022classifier} contrasts conditional and unconditional passes across Diffusion Transformers~\citep{peebles2023scalable,esser2024scaling,ma2024sit,flux2024,yu2025repa,bfl2026flux2} at $2\times$ NFE.
Attention-perturbation rules~\citep{hong2023sag,ahn2024pag} and refined guidance schedules~\citep{karras2024guiding,kynkaanniemi2024applying,sadat2024cads,chung2025cfgpp,fan2025cfgzero,sadat2025apg,park2026sprint} still evaluate two passes per guided step, and fast solvers or few-step flows reduce total step counts~\citep{salimans2022progressive,song2023consistency,lu2025dpmsolverpp,frans2025shortcut,zhou2025imm,geng2025meanflow}.
Prior guidance-free methods distill a CFG teacher~\citep{meng2023distillation,agd2025}, train or fine-tune backbones with modified losses~\citep{chen2025visual,hur2026scale,lin2026cafm,tang2025diffusion}, add auxiliary heads~\citep{zhou2026internal,fu2026ssg}, or run test-time correctors~\citep{ahn2026correction}.

\paragraph{Training-only branches.}
In Diffusion Transformers, representation-alignment methods attach training-only projection heads to match external encoders over hundreds of pre-training epochs~\citep{yu2025repa,wu2025reg,leng2025repae,fu2026repi}.
Related pre-training schemes regularize internal features or autoencoders~\citep{wang2025diffuse,zheng2026rae}, yet these models still rely on CFG at inference.
Outside Diffusion Transformers, auxiliary training-only branches prevent collapse via stop-gradient predictors in SimSiam~\citep{chen2021exploring}, fold into one function-preserving layer in RepVGG~\citep{ding2021repvgg}, or absorb spurious features during fine-tuning~\citep{goyal2025shortcuts}.
Our temporary upper-half shortcuts instead oppose the input linear layer $W(t)$ during denoising MSE post-training and are discarded at inference to alter the forward pass (\cref{sec:discussion}).

\paragraph{Cross-step feature reuse.}
Feature-caching methods~\citep{ma2024deepcache,zou2025toca,liu2025taylorseer} skip blocks across steps, and looped Transformers~\citep{chng2026looped} repeat weight-tied blocks within a step.
Recycling~\citep{jumper2021highly}, self-conditioned or recurrent diffusion~\citep{chen2023analog,jabri2023scalable,huang2025selfforcing}, and Conditioning Residuals~\citep{xiang2025conditioning} train backbones end-to-end on previous predictions or pooled states.
Concurrent fwDiT~\citep{gilo2026fwdit} trains a $6$-block Transformer projector with backbone LoRA~\citep{hu2022lora} under a cross-step hypothesis.
In contrast, we show that current-step features work without cross-step state (\cref{tab:reuse_main}), resolve the denoising MSE conflict with temporary shortcuts, and replace CFG with one linear layer on a frozen backbone.

\section{Discussion}\label{sec:discussion}

\begin{table}[!t]
\caption{\textbf{Post-training SiT-B/2 pre-trained with $0\%$ label dropout.} ImageNet-256 generation after $80$-epoch pre-training from scratch and $2$-epoch frozen \method post-training.}
\label{tab:pretrain_drop0}
\vskip 0.03in
\centering
\footnotesize
\setlength{\tabcolsep}{4.2pt}
\renewcommand{\arraystretch}{1.03}
\begin{tabular}{llccc}
\toprule
sampler (NFE) & method & FID $\downarrow$ & IS $\uparrow$ & $\text{FD}_{\text{DINOv2}} \downarrow$ \\
\midrule
\multirow{2}{*}{AB2 ($50$)} & Unguided & 35.72 & 42.8 & 747.1 \\
 & \cellcolor{gray!10}\method ($\alpha{=}1.00$) & \cellcolor{gray!10}\textbf{17.23} & \cellcolor{gray!10}\textbf{73.4} & \cellcolor{gray!10}\textbf{499.6} \\
\midrule
\multirow{2}{*}{SDE ($250$)} & Unguided & 33.84 & 45.7 & 729.0 \\
 & \cellcolor{gray!10}\method ($\alpha{=}1.05$) & \cellcolor{gray!10}\textbf{17.48} & \cellcolor{gray!10}\textbf{72.5} & \cellcolor{gray!10}\textbf{473.6} \\
\bottomrule
\end{tabular}
\vspace{-1.0mm}
\end{table}

\paragraph{Pre-training without label dropout.}
Guidance methods typically assume that moving away from $\mu_c$~\citep{backour2026variance} requires contrasting against an unconditional branch or a weaker reference model~\citep{ho2022classifier,karras2024guiding}, so Diffusion Transformers drop class or text conditions during pre-training solely to support CFG.
To test whether \method needs a trained unconditional branch, we pre-train SiT-B/2 from scratch on ImageNet-256 under the official setup~\citep{ma2024sit} with $0\%$ label dropout for $80$ epochs ($400\text{K}$ steps) so the null token stays untrained.
Two epochs of frozen \method post-training with shortcuts at blocks $(7, 9)$ lower unguided FID by $52\%$ with AB2 and $48\%$ with SDE (\cref{tab:pretrain_drop0}).
The signal replacing CFG thus comes from conditional deep features rather than label dropout.

\paragraph{Altering the forward pass at inference.}
Structural re-parameterization such as RepVGG~\citep{ding2021repvgg} folds training branches into one layer so inference evaluates the exact training function.
\method inverts this principle because identical training and inference passes hold MSE predictions near the pre-trained model.
Removing the upper-half shortcuts at inference alters the forward pass so $W(t)$ takes effect.
Guidance distillation~\citep{meng2023distillation,agd2025} regresses a CFG teacher and inherits high-guidance oversaturation, pixel clipping ($5.24\%$ on $4$-step FLUX.2, \cref{tab:app_coco_color}), and lower Recall ($0.38$, \cref{tab:t2i_flux2}).
Post-training \method on real data avoids teacher passes, preserves colors, and applies without an unconditional branch (\cref{tab:pretrain_drop0}).

\paragraph{Strong guidance in text-to-image generation.}
Text-to-image models often use strong guidance ($w = 4$ on FLUX.2) for composition at the cost of mode coverage and color balance.
In $32$ NFE on FLUX.2, \method achieves lower zero-shot MS-COCO FID ($18.16$ vs.\ $27.09$), natural saturation, and higher Recall than $64$-NFE CFG (\cref{tab:t2i_flux2,tab:app_coco_color}).
At $\alpha = 0.65$, it closes $41\%$ of the GenEval and $51\%$ of the DPG-Bench gap at half the compute.
The remaining gap arises because \method steers only image tokens with one $d \times d$ matrix trained on short CC12M captions rather than running a $4\text{B}$ empty-prompt pass.
Denser captions or text-feature feedback are natural next steps.

\section{Conclusion}\label{sec:conclusion}

We showed that one input linear layer (\method) eliminates Classifier-Free Guidance on a frozen Diffusion Transformer under its original denoising MSE.
Pairing this layer with two temporary upper-half shortcuts during post-training and removing them at inference releases its update, and cached previous-step features run $N$-step sampling at half the compute of CFG.
Across $130\text{M}$--$675\text{M}$ ImageNet models, zero-shot FLUX.2-klein-base-4B generation, and pre-training without label dropout, \method delivers strong unguided quality and matches or surpasses CFG at XL/2 scale.
These results show that pre-trained Diffusion Transformers already compute the deep semantic features needed for conditional generation, and one linear layer suffices to use them.

\newpage
\bibliography{references}
\bibliographystyle{arxiv_preprint}

\newpage
\appendix
\crefalias{section}{appendix}
\crefalias{subsection}{appendix}
\onecolumn
\section*{\Large Appendix}
\section{Implementation Details}\label{app:details}

\subsection{Training Setup}\label{app:hparams}

\paragraph{Architecture.}
Across all six Diffusion Transformers, the pre-trained weights $\theta_0$ remain frozen (\cref{tab:app_hparams}), and deep features are normalized with parameter-free channel LayerNorm ($\varepsilon = 10^{-6}$).
When varying feature depth $\ell$ on SiT-XL/2 (\cref{tab:abl_tap}), the first shortcut scales proportionally as $\ell_1 = \operatorname{round}(16\ell / 22)$, which places shortcuts at $(12, 16)$ for $\ell = 16$ and $(20, 28)$ for $\ell = 28$.
On FLUX.2-klein-base-4B~\citep{bfl2026flux2}, which stacks $5$ double-stream and $20$ single-stream blocks ($25$ blocks total), sequential indices $(\ell_1, \ell) = (14, 20)$ correspond to single-stream blocks $9$ and $15$ and act only on the $1{,}024$ image tokens.
Timestep modulation $W(t)$ (\cref{eq:w_tmod}) uses a two-layer SiLU bottleneck MLP of width $128$ on ImageNet and $256$ on FLUX.2, with $W$, the bottleneck output layer, $D_1$, and $D_2$ zero-initialized.
On any fixed $N$-step schedule $\{t_k\}_{k=1}^N$, $(g(t_k), s(t_k))$ can fold offline into $W_k = \operatorname{diag}(\mathbf{1} + s(t_k))\,W\,\operatorname{diag}(\mathbf{1} + g(t_k))$, so inference adds only one $d \times d$ matrix multiply per token ($+0.29\%$ FLOPs per step on XL/2).

\paragraph{Datasets.}
ImageNet-1K~\citep{deng2009imagenet} models train at $256 \times 256$ resolution using each backbone's official VAE.
DiT and SiT use \texttt{sd-vae-ft-ema}~\citep{rombach2022high} with horizontal flips, and REPA-SiT-XL/2 uses \texttt{sd-vae-ft-mse} without flips~\citep{yu2025repa}.
FLUX.2 trains on $74{,}321$ CC12M photographs~\citep{changpinyo2021cc12m} filtered for minimum side at least $512$ pixels, aspect ratio at most $2.0$, no stock watermarks, and zero overlap with MS-COCO.
Each photograph is center-cropped to $512 \times 512$, and captions are encoded with the frozen Qwen3 text encoder~\citep{qwen3tech2025}.

\paragraph{Optimization.}
Every model minimizes its pre-training denoising loss with $0\%$ label or text dropout.
DiT-XL/2 uses $\epsilon$-MSE plus the variational lower bound, and SiT, REPA, and FLUX.2 use flow-matching velocity MSE.
ImageNet models sample training timesteps uniformly from $t \sim \mathcal{U}(0, 1)$, and FLUX.2 samples from a shifted logit-normal distribution with $\mu = 0.80$ and $\sigma = 1.0$.
We optimize with AdamW~\citep{loshchilov2019decoupled} in \texttt{bf16} on four NVIDIA H100 GPUs using $(\beta_1, \beta_2) = (0.9, 0.999)$, zero weight decay, gradient clipping at $1.0$, and EMA decay $0.999$.
All trainable parameters share a constant learning rate of $3 \times 10^{-4}$ with no warmup or decay across every backbone.

\begin{table}[!ht]
\caption{\textbf{Post-training configurations across six frozen Diffusion Transformers.} All runs use $0\%$ label or text dropout, zero initialization, constant learning rate $3 \times 10^{-4}$, and EMA decay $0.999$ on four H100 GPUs.}\label{tab:app_hparams}
\vspace{3pt}
\centering
\scriptsize
\setlength{\tabcolsep}{2.0pt}
\renewcommand{\arraystretch}{1.05}
\begin{tabular}{lcccccc}
\toprule
configuration & SiT-B/2 & SiT-L/2 & SiT-XL/2 & REPA-SiT-XL/2 & DiT-XL/2 & FLUX.2-klein-base-4B \\
\midrule
frozen / inference params & 130M / 131M & 458M / 460M & 675M / 677M & 675M / 677M & 675M / 677M & 3.88B / 3.89B \\
blocks $L$ / width $d$ & 12 / 768 & 24 / 1,024 & 28 / 1,152 & 28 / 1,152 & 28 / 1,152 & 5+20 / 3,072 \\
feature block $\ell$ & 9 (75\%) & 19 (79\%) & 22 (79\%) & 22 (79\%) & 22 (79\%) & 20 (80\%) \\
temporary shortcuts $(\ell_1, \ell)$ & (7, 9) & (14, 19) & (16, 22) & (16, 22) & (16, 22) & (14, 20) \\
post-training dataset & ImageNet-1K & ImageNet-1K & ImageNet-1K & ImageNet-1K & ImageNet-1K & CC12M (74K) \\
resolution / tokens $T$ & $256^2$ / 256 & $256^2$ / 256 & $256^2$ / 256 & $256^2$ / 256 & $256^2$ / 256 & $512^2$ / 1,024 \\
batch size / steps (epochs) & 256 / 10K (2.0) & 256 / 10K (2.0) & 256 / 10K (2.0) & 256 / 10K (2.0) & 256 / 10K (2.0) & 64 / 6K (5.2) \\
$4{\times}\text{H100}$ training time & 9 min & 24 min & 44 min & 33 min & 34 min & 2.1 h \\
default solver / scale $\alpha$ & SDE / 1.00 & SDE / 1.00 & SDE / 0.85 & SDE / 0.90 & DDPM / 0.85 & Euler / 0.35--0.65 \\
\bottomrule
\end{tabular}
\end{table}

\subsection{Evaluation Protocol}\label{app:solvers}\label{app:eval_protocol}

\paragraph{Solvers.}
All compared methods share identical time grids and initial Gaussian noise when evaluated with the same solver and step count.
On SiT and REPA, few-step deterministic sampling uses Euler or two-step Adams--Bashforth (AB2), and stochastic sampling uses the Euler--Maruyama SDE solver~\citep{ma2024sit,yu2025repa}.
On REPA-SiT-XL/2, Interval CFG~\citep{kynkaanniemi2024applying,yu2025repa} follows the official guidance interval $t \in [0.30, 1.00]$.
It evaluates the unconditional pass only over the final $70\%$ of steps ($54$, $250$, and $422$ NFE for $32$, $148$, and $250$ steps).
On DiT-XL/2, deterministic and stochastic evaluations use DDIM~\citep{song2021ddim} and respaced DDPM~\citep{peebles2023scalable}.
On FLUX.2-klein-base-4B, all methods use the official resolution-shifted Euler schedule~\citep{bfl2026flux2}.

\paragraph{Metrics.}
ImageNet-256 evaluations draw $50{,}000$ class-balanced samples and compute ADM FID~\citep{heusel2017gans}, sFID~\citep{nash2021generating}, IS~\citep{salimans2016improved}, Precision and Recall~\citep{kynkaanniemi2019improved}, and $\text{FD}_{\text{DINOv2}}$~\citep{stein2023exposing,oquab2024dinov2}.
Single-H100 latency (\texttt{ms/img}) measures the \texttt{bf16} denoising loop after warmup.
Zero-shot text-to-image evaluations generate $5{,}000$ images at $512 \times 512$ resolution on MS-COCO \texttt{val2017}~\citep{lin2014microsoft} with paired per-prompt seeds.
We report ADM metrics, $\text{FD}_{\text{DINOv2}}$, DFN5B-CLIP~\citep{radford2021learning,fang2024dfn}, PickScore~\citep{kirstain2023pick}, HPSv2.1~\citep{wu2023human}, ImageReward~\citep{xu2023imagereward}, and LAION Aesthetic v2~\citep{schuhmann2022laion}.
We also evaluate compositional object-detection accuracy on GenEval~\citep{ghosh2023geneval} over $2{,}212$ images using Mask2Former-Swin-S and CLIP ViT-L/14, and proposition VQA accuracy on DPG-Bench~\citep{hu2024ella} over $1{,}065$ prompts using \texttt{mPLUG-large}.

\paragraph{Linear probe.}
For the deep-feature probe ($\ell = 22$) in \cref{tab:abl_readout}, we sample $1{,}600$ ImageNet-1K latents across $100$ classes at $t = 0.20$ and split them evenly into $800$ training and $800$ test images ($204{,}800$ test tokens).
Hyperparameters for ridge regression, the two-layer SiLU MLP, and the one-block spatial Transformer are chosen on a $600 / 200$ validation split before refitting on all $800$ training images.

\paragraph{Baselines.}
Parameter-efficient fine-tuning baselines attach rank-$32$ LoRA~\citep{hu2022lora} ($16.5\text{M}$ parameters on SiT-XL/2 and $33.4\text{M}$ on FLUX.2, evaluated unmerged in \cref{tab:t2i_flux2,tab:app_flux2_dist}) or DiffFit~\citep{xie2023difffit} under the same $0\%$-dropout schedule.
For concurrent fwDiT~\citep{gilo2026fwdit}, we evaluate the official $K = 6$ checkpoints ($820\text{M}$ parameters) at $205$ steps, or roughly $250$ FLOP-equivalent NFE, on the same $50{,}000$ noise seeds.
External training budgets in \cref{tab:main_imagenet} follow reported schedules, including the $1400$-epoch default pre-training setup of Model-Guidance~\citep{tang2025diffusion} and the $<5\%$ fine-tuning bound ($<70$ epochs) of SCALE~\citep{hur2026scale}.

\section{Mathematical Analysis}\label{app:math}\label{app:math_zerograd}\label{app:math_proj}

\paragraph{Opposing updates under MSE post-training.}
For $z = (x_t, t, y)$, let $\mu_c(z) = \mathbb{E}[v^* \mid z]$ denote the conditional mean and $r(z) = \mu_c(z) - v_{\theta_0}(z)$ denote the residual of the frozen backbone.
Because $\bar{h} = \mathrm{LN}(\mathrm{sg}(h_\ell(z)))$ is deterministic given $z$ and $\mathbb{E}[v^* - \mu_c(z) \mid z] = \mathbf{0}$, any training update $f(z) = v(1) - v_{\theta_0}(z)$ satisfies
\begin{equation}\label{eq:app_mse_decomp}
  \mathcal{L}(f) = \mathbb{E}\big\|f(z) - r(z)\big\|_2^2 + \mathbb{E}\big\|\mu_c(z) - v^*\big\|_2^2.
\end{equation}
Reducing MSE below $\mathcal{L}(\mathbf{0})$ forces $(\mathbb{E}\|f\|_2^2)^{1/2} < 2(\mathbb{E}\|r\|_2^2)^{1/2}$, which holds training $W(t)$ directly ($s_D = 0$) near $\mu_c$ ($5.38$ FID on $250$-step SiT-XL/2).
Training $W(t)$ directly without shortcuts reaches only $+0.05$ mean cosine similarity with $v_c - v_\varnothing$ on $512$ diagnostic ImageNet latents at $t = 0.20$, compared with $+0.38$ when trained with temporary shortcuts (\cref{fig:curves}c).

Near zero initialization, we linearize the updates from $W(t)$ and $(D_1, D_2)$ as $\Delta_W(z) = J_W(z)W(t)\bar{h}$ and $\Delta_D(z) = J_{D_1}(z)D_1\bar{h} + J_{D_2}(z)D_2\bar{h}$.
Here $\Delta_D$ spans the shortcut subspace $\mathcal{S}_D$ under the $L^2$ inner product $\langle u, w\rangle = \mathbb{E}[u(z)^\top w(z)]$, and the linearized objective becomes $\min_{W, D_1, D_2}\mathbb{E}\|\Delta_W + \Delta_D - r\|_2^2$.
Minimizing over $\Delta_D \in \mathcal{S}_D$ yields orthogonal projection $\Delta_D^* = \Pi_{\mathcal{S}_D}(r - \Delta_W^*)$, so $\mathbb{E}[\Delta_D^{*\top}(\Delta_W^* + \Delta_D^* - r)] = 0$.
Across $512$ diagnostic ImageNet latents and nine evenly spaced noise levels $t \in \{0.1, \dots, 0.9\}$ on SiT-XL/2, post-training \method lowers mean MSE with shortcuts active from $0.7124$ to $0.7103$, so $2\mathbb{E}[(\Delta_W^* + \Delta_D^*)^\top r] > \mathbb{E}\|\Delta_W^* + \Delta_D^*\|_2^2 > 0$.
Because $J_W$ traverses all $L$ self-attention blocks from block $0$ and shares the residual stream with $(\ell_1, \ell)$, $\Delta_W^*$ reduces error on $r(z)$ and has a non-zero component $\Pi_{\mathcal{S}_D}\Delta_W^* \neq \mathbf{0}$ in $\mathcal{S}_D$.
Whenever upper-half shortcuts capture less of $r(z)$ than of $\Delta_W^*$ so that $(\mathbb{E}\|\Pi_{\mathcal{S}_D} r\|_2^2)^{1/2} < (\mathbb{E}\|\Pi_{\mathcal{S}_D}\Delta_W^*\|_2^2)^{1/2}$, Cauchy--Schwarz gives $\Delta_D^* \neq \mathbf{0}$, $\mathbb{E}[\Delta_D^{*\top} r] < \mathbb{E}\|\Delta_D^*\|_2^2$, and self-adjointness of $\Pi_{\mathcal{S}_D}$ yields
\begin{equation}\label{eq:app_var_contrast}
  \mathbb{E}\big[\Delta_W^{*\top}\Delta_D^*\big] = -\mathbb{E}\big\|\Delta_D^*\big\|_2^2 + \mathbb{E}\big[\Delta_D^{*\top} r\big] = -\mathbb{E}\big\|\Pi_{\mathcal{S}_D}\Delta_W^*\big\|_2^2 + \mathbb{E}\big[(\Pi_{\mathcal{S}_D}\Delta_W^*)^\top (\Pi_{\mathcal{S}_D} r)\big] < 0.
\end{equation}
Expanding $v(s_D)$ around the trained point $s_D = 1$ gives $v(s_D) = v(1) + (s_D - 1)\Delta_D^* + O((1 - s_D)^2)$, so setting $s_D = 0$ at inference yields the first-order approximation $v(0) \approx v(1) - \Delta_D^* \approx v_{\theta_0} + \Delta_W^*$.

Empirically, the discrete shortcut update $\Delta_D = v(1) - v(0)$ and the input update $\Delta_W = v(0) - v_{\theta_0}$ point in opposite directions and project with opposite signs onto $v_c - v_\varnothing$ (\cref{fig:curves}c).
Across all tested backbones at high-to-intermediate noise, peak $\cos(\Delta_W, \Delta_D)$ reaches $-0.73$ on SiT-XL/2, $-0.74$ on REPA-SiT-XL/2, $-0.81$ on SiT-L/2 and FLUX.2-klein-base-4B, $-0.85$ on SiT-B/2, $-0.86$ on $0\%$-dropout SiT-B/2, and $-0.92$ on DiT-XL/2.

\paragraph{Previous-step feature reuse.}
Parameter-free LayerNorm bounds per-token norms by $\sqrt{d}$.
Along a smooth deterministic $N$-step grid ($\Delta t_k = O(1/N)$) under local Lipschitz continuity, the one-step lag scales as $\|\bar{h}_{k-1} - \bar{h}_k\|_2 = O(\Delta t_k)$, so cached features $\bar{h}_{k-1}$ approximate same-step features to first order.
Along a $64$-step SiT-XL/2 trajectory, consecutive normalized features maintain $0.9998$ mean cosine similarity (minimum $0.9960$).

\section{Additional Quantitative Benchmarks}\label{app:full_tables}\label{app:t2i_pref}

\cref{tab:app_scaling_ext} reports $250$-step single-H100 inference latencies (\texttt{ms/img}) across all five frozen ImageNet-256 backbones complementing \cref{tab:main_imagenet}.
\cref{tab:app_fewstep} further reports multi-step and cross-solver results across frozen SiT-XL/2 and REPA-SiT-XL/2 using the single post-trained \method checkpoint of each backbone.
On both backbones, the same post-trained checkpoint transfers directly across deterministic (Euler, AB2) and stochastic (SDE) solvers without retraining.
On $250$-step REPA-SiT-XL/2, default $W(t)$ at block $\ell = 22$ reaches $1.32$ FID and $46.5$ $\text{FD}_{\text{DINOv2}}$ (\cref{tab:app_fewstep}).
At the same inference scale, a static matrix $W$ applies unattenuated late-step feedback that lowers $\text{FD}_{\text{DINOv2}}$ to $39.1$ yet raises FID to $1.67$.
Extracting features earlier at block $\ell = 16$ with $W(t)$ reaches $1.48$ FID and $60.5$ $\text{FD}_{\text{DINOv2}}$.

\begin{table}[!ht]
\caption{\textbf{Single-H100 inference latency across five frozen Diffusion Transformers on ImageNet $256\times 256$.} Wall-clock \texttt{bf16} denoising latency (\texttt{ms/img}) for $250$-step sampling. Guided sampling uses $500$-NFE CFG ($w = 1.5$) on DiT and SiT and $422$-NFE Interval CFG ($w = 1.8$) on REPA-SiT-XL/2.}\label{tab:app_scaling_ext}
\vspace{3pt}
\centering
\scriptsize
\setlength{\tabcolsep}{4.2pt}
\renewcommand{\arraystretch}{1.05}
\begin{tabular}{lccccccc}
\toprule
 & \multicolumn{2}{c}{Unguided ($250$ NFE)} & \multicolumn{2}{c}{\method ($250$ NFE)} & \multicolumn{2}{c}{CFG / Interval CFG} & \\
\cmidrule(lr){2-3}\cmidrule(lr){4-5}\cmidrule(lr){6-7}
backbone & params & ms/img & params & ms/img & NFE & ms/img & \method speedup \\
\midrule
SiT-B/2~\citep{ma2024sit} & 130M & 32.7 & 131M & 36.5 & 500 & 65.2 & $1.79\times$ \\
SiT-L/2~\citep{ma2024sit} & 458M & 95.6 & 460M & 99.9 & 500 & 191.2 & $1.91\times$ \\
DiT-XL/2~\citep{peebles2023scalable} & 675M & 141.6 & 677M & 143.0 & 500 & 283.3 & $1.98\times$ \\
SiT-XL/2~\citep{ma2024sit} & 675M & 142.5 & 677M & 144.5 & 500 & 284.1 & $1.97\times$ \\
REPA-SiT-XL/2~\citep{yu2025repa} & 675M & 140.0 & 677M & 143.1 & 422 & 237.6 & $1.66\times$ \\
\bottomrule
\end{tabular}
\end{table}

\begin{table}[!ht]
\caption{\textbf{Multi-step and cross-solver ImageNet-256 benchmark on SiT-XL/2 and REPA-SiT-XL/2.} Each row evaluates the same $10\text{K}$-step \method checkpoint without guidance across $50{,}000$ samples. Gray rows denote guided samplers, and bold marks the best guidance-free result per block.}\label{tab:app_fewstep}
\vspace{3pt}
\centering
\scriptsize
\setlength{\tabcolsep}{2.5pt}
\renewcommand{\arraystretch}{1.04}
\begin{tabular}{llccccccccc}
\toprule
backbone & method (solver) & steps / NFE & ms/img & FID $\downarrow$ & sFID $\downarrow$ & IS $\uparrow$ & Prec.\ $\uparrow$ & Rec.\ $\uparrow$ & $\text{FD}_{\text{DINOv2}} \downarrow$ \\
\midrule
\multirow{15}{*}{SiT-XL/2}
  & Unguided (AB2) & 8 / 8 & 4.6 & 16.69 & 10.65 & 101.0 & 0.64 & \textbf{0.65} & 340.8 \\
  & \textcolor{black!52}{CFG ($w{=}1.5$, AB2)} & \textcolor{black!52}{4 / 8} & \textcolor{black!52}{4.6} & \textcolor{black!52}{15.22} & \textcolor{black!52}{11.26} & \textcolor{black!52}{137.5} & \textcolor{black!52}{0.66} & \textcolor{black!52}{0.51} & \textcolor{black!52}{325.3} \\
  & \cellcolor{gray!10}\method ($\alpha{=}1.30$, AB2) & \cellcolor{gray!10}8 / 8 & \cellcolor{gray!10}4.6 & \cellcolor{gray!10}\textbf{4.00} & \cellcolor{gray!10}\textbf{6.53} & \cellcolor{gray!10}\textbf{210.4} & \cellcolor{gray!10}\textbf{0.80} & \cellcolor{gray!10}0.54 & \cellcolor{gray!10}\textbf{139.6} \\
\cmidrule{2-10}
  & Unguided (AB2) & 16 / 16 & 9.1 & 11.62 & 7.67 & 115.7 & 0.67 & \textbf{0.67} & 274.5 \\
  & \textcolor{black!52}{CFG ($w{=}1.5$, AB2)} & \textcolor{black!52}{8 / 16} & \textcolor{black!52}{9.0} & \textcolor{black!52}{4.04} & \textcolor{black!52}{6.62} & \textcolor{black!52}{215.5} & \textcolor{black!52}{0.78} & \textcolor{black!52}{0.57} & \textcolor{black!52}{163.1} \\
  & \cellcolor{gray!10}\method ($\alpha{=}1.40$, AB2) & \cellcolor{gray!10}16 / 16 & \cellcolor{gray!10}9.2 & \cellcolor{gray!10}\textbf{2.29} & \cellcolor{gray!10}\textbf{4.74} & \cellcolor{gray!10}\textbf{244.1} & \cellcolor{gray!10}\textbf{0.83} & \cellcolor{gray!10}0.57 & \cellcolor{gray!10}\textbf{90.0} \\
\cmidrule{2-10}
  & Unguided (AB2) & 32 / 32 & 18.1 & 9.96 & 6.58 & 122.5 & 0.67 & \textbf{0.68} & 252.9 \\
  & \textcolor{black!52}{CFG ($w{=}1.5$, AB2)} & \textcolor{black!52}{16 / 32} & \textcolor{black!52}{18.1} & \textcolor{black!52}{2.36} & \textcolor{black!52}{4.99} & \textcolor{black!52}{242.2} & \textcolor{black!52}{0.80} & \textcolor{black!52}{0.60} & \textcolor{black!52}{120.2} \\
  & \cellcolor{gray!10}\method ($\alpha{=}1.15$, AB2) & \cellcolor{gray!10}32 / 32 & \cellcolor{gray!10}18.3 & \cellcolor{gray!10}\textbf{1.99} & \cellcolor{gray!10}\textbf{4.16} & \cellcolor{gray!10}\textbf{239.4} & \cellcolor{gray!10}\textbf{0.81} & \cellcolor{gray!10}0.60 & \cellcolor{gray!10}\textbf{86.9} \\
\cmidrule{2-10}
  & Unguided (AB2) & 64 / 64 & 36.3 & 9.62 & 6.42 & 124.7 & 0.67 & \textbf{0.68} & 247.9 \\
  & \textcolor{black!52}{CFG ($w{=}1.5$, Euler)} & \textcolor{black!52}{32 / 64} & \textcolor{black!52}{36.3} & \textcolor{black!52}{2.49} & \textcolor{black!52}{4.71} & \textcolor{black!52}{244.0} & \textcolor{black!52}{0.80} & \textcolor{black!52}{0.59} & \textcolor{black!52}{120.9} \\
  & \textcolor{black!52}{CFG ($w{=}1.5$, AB2)} & \textcolor{black!52}{32 / 64} & \textcolor{black!52}{36.3} & \textcolor{black!52}{2.04} & \textcolor{black!52}{4.58} & \textcolor{black!52}{251.4} & \textcolor{black!52}{0.81} & \textcolor{black!52}{0.60} & \textcolor{black!52}{108.4} \\
  & \cellcolor{gray!10}\method ($\alpha{=}1.00$, Euler) & \cellcolor{gray!10}64 / 64 & \cellcolor{gray!10}36.6 & \cellcolor{gray!10}1.98 & \cellcolor{gray!10}\textbf{3.90} & \cellcolor{gray!10}233.1 & \cellcolor{gray!10}0.80 & \cellcolor{gray!10}0.60 & \cellcolor{gray!10}88.7 \\
  & \cellcolor{gray!10}\method ($\alpha{=}1.00$, AB2) & \cellcolor{gray!10}64 / 64 & \cellcolor{gray!10}36.6 & \cellcolor{gray!10}\textbf{1.94} & \cellcolor{gray!10}4.08 & \cellcolor{gray!10}231.8 & \cellcolor{gray!10}0.80 & \cellcolor{gray!10}0.62 & \cellcolor{gray!10}89.4 \\
  & \cellcolor{gray!10}\method ($\alpha{=}1.00$, SDE) & \cellcolor{gray!10}64 / 64 & \cellcolor{gray!10}37.0 & \cellcolor{gray!10}1.95 & \cellcolor{gray!10}4.33 & \cellcolor{gray!10}\textbf{235.6} & \cellcolor{gray!10}\textbf{0.81} & \cellcolor{gray!10}0.60 & \cellcolor{gray!10}\textbf{86.8} \\
\midrule
\multirow{7}{*}{REPA-SiT-XL/2}
  & Unguided (AB2) & 64 / 64 & 35.8 & 6.56 & 5.64 & 150.4 & 0.69 & \textbf{0.70} & 161.4 \\
  & \textcolor{black!52}{Interval CFG ($w{=}1.8$, AB2)} & \textcolor{black!52}{32 / 54} & \textcolor{black!52}{30.4} & \textcolor{black!52}{1.52} & \textcolor{black!52}{4.70} & \textcolor{black!52}{276.2} & \textcolor{black!52}{0.77} & \textcolor{black!52}{0.66} & \textcolor{black!52}{71.5} \\
  & \cellcolor{gray!10}\method ($\alpha{=}0.75$, Euler) & \cellcolor{gray!10}64 / 64 & \cellcolor{gray!10}36.6 & \cellcolor{gray!10}1.89 & \cellcolor{gray!10}\textbf{3.96} & \cellcolor{gray!10}221.3 & \cellcolor{gray!10}0.75 & \cellcolor{gray!10}0.67 & \cellcolor{gray!10}75.2 \\
  & \cellcolor{gray!10}\method ($\alpha{=}0.90$, AB2) & \cellcolor{gray!10}64 / 64 & \cellcolor{gray!10}36.6 & \cellcolor{gray!10}\textbf{1.60} & \cellcolor{gray!10}3.98 & \cellcolor{gray!10}\textbf{229.7} & \cellcolor{gray!10}\textbf{0.76} & \cellcolor{gray!10}0.68 & \cellcolor{gray!10}\textbf{67.7} \\
\cmidrule{2-10}
  & Unguided (SDE) & 250 / 250 & 140.0 & 5.80 & 5.67 & 156.7 & 0.70 & \textbf{0.68} & 143.0 \\
  & \textcolor{black!52}{Interval CFG ($w{=}1.8$, SDE)} & \textcolor{black!52}{250 / 422} & \textcolor{black!52}{237.6} & \textcolor{black!52}{1.30} & \textcolor{black!52}{4.62} & \textcolor{black!52}{307.1} & \textcolor{black!52}{0.79} & \textcolor{black!52}{0.65} & \textcolor{black!52}{53.8} \\
  & \cellcolor{gray!10}\method ($\alpha{=}0.90$, SDE) & \cellcolor{gray!10}250 / 250 & \cellcolor{gray!10}143.1 & \cellcolor{gray!10}\textbf{1.32} & \cellcolor{gray!10}\textbf{4.04} & \cellcolor{gray!10}\textbf{252.5} & \cellcolor{gray!10}\textbf{0.78} & \cellcolor{gray!10}0.66 & \cellcolor{gray!10}\textbf{46.5} \\
\bottomrule
\end{tabular}
\end{table}

\clearpage
\cref{tab:app_coco_color} compares HSV saturation, RGB contrast, and pixel-clipping rates ($8$-bit RGB values in $[0, 2] \cup [253, 255]$) against real MS-COCO \texttt{val2017} photographs across $1{,}250$ paired prompts.

\cref{tab:app_flux2_dist} reports the full zero-shot MS-COCO \texttt{val2017} benchmark and paired win rates against unguided sampling on FLUX.2-klein-base-4B.
Rank-$32$ LoRA ($33.4\text{M}$ parameters) reaches lower training MSE than \method ($0.667$ vs.\ $0.674$), yet fails to improve PickScore win rate ($49.2\%$).
Keeping the temporary shortcuts active at inference ($\alpha = 0.50$) over-cancels the scaled output update from the input layer and raises COCO FID to $31.29$.
\cref{tab:app_flux2_comp} lists the subtask breakdowns on GenEval and DPG-Bench.
Rank-$32$ LoRA degrades both overall accuracy scores below unguided sampling, and removing temporary shortcuts in \method improves all six GenEval subtasks and four of the five DPG-Bench categories.

\begin{table}[!ht]
\caption{\textbf{Color and clipping statistics on MS-COCO \texttt{val2017} with FLUX.2-klein-base-4B.} Computed over $1{,}250$ paired prompts at $512 \times 512$ resolution. Bold marks the guidance-free color and contrast statistics closest to real photographs.}\label{tab:app_coco_color}
\vspace{3pt}
\centering
\scriptsize
\setlength{\tabcolsep}{4.5pt}
\renewcommand{\arraystretch}{1.04}
\begin{tabular}{lcccc}
\toprule
method & Sat.\ mean & Sat.\ p95 & RGB std & Clip \% \\
\midrule
\textcolor{black!52}{Real COCO \texttt{val2017}} & \textcolor{black!52}{0.317} & \textcolor{black!52}{0.677} & \textcolor{black!52}{0.249} & \textcolor{black!52}{3.92} \\
\textcolor{black!52}{CFG ($w{=}4.0$, 64 NFE)} & \textcolor{black!52}{0.369} & \textcolor{black!52}{0.770} & \textcolor{black!52}{0.265} & \textcolor{black!52}{4.32} \\
\textcolor{black!52}{FLUX.2-klein-4B ($4$-step dist.)} & \textcolor{black!52}{0.271} & \textcolor{black!52}{0.650} & \textcolor{black!52}{0.269} & \textcolor{black!52}{5.24} \\
\midrule
Unguided ($w{=}1.0$) & 0.301 & 0.624 & 0.232 & 3.16 \\
LoRA-$r32$ ($0\%$ drop) & 0.293 & 0.622 & 0.238 & 2.31 \\
\rowcolor{gray!10}\method ($\alpha{=}0.35$) & \textbf{0.319} & \textbf{0.690} & \textbf{0.254} & 3.08 \\
\rowcolor{gray!10}\method ($\alpha{=}0.50$) & 0.324 & 0.704 & 0.257 & 3.02 \\
\rowcolor{gray!10}\method ($\alpha{=}0.65$) & 0.325 & 0.710 & 0.258 & 2.87 \\
\bottomrule
\end{tabular}
\end{table}

\begin{table}[!ht]
\caption{\textbf{Zero-shot MS-COCO \texttt{val2017} metrics and paired win rates on FLUX.2-klein-base-4B.} All post-trained models train for $6\text{K}$ steps without text dropout on CC12M photographs and are evaluated on $5{,}000$ prompts at $512\times 512$ resolution. Time denotes total $4$-GPU generation time, and Win\% reports paired win rates over Unguided ($w = 1.0$) on HPSv2.1 and PickScore ($80.3\%$ on ImageReward at $\alpha = 0.65$).}\label{tab:app_flux2_dist}
\vspace{3pt}
\centering
\scriptsize
\setlength{\tabcolsep}{1.65pt}
\renewcommand{\arraystretch}{1.04}
\begin{tabular}{lccccccccccccc}
\toprule
method & st./NFE & time (s) & FID $\downarrow$ & sFID $\downarrow$ & IS $\uparrow$ & P / R & $\text{FD}_{\text{DINOv2}} \downarrow$ & CLIP $\uparrow$ & Pick $\uparrow$ & HPS $\uparrow$ & IR $\uparrow$ & Aesth.\ $\uparrow$ & Win\% (HPS / Pick) \\
\midrule
\textcolor{black!52}{Real COCO \texttt{val2017}} & \textcolor{black!52}{--} & \textcolor{black!52}{--} & \textcolor{black!52}{0.00} & \textcolor{black!52}{0.00} & \textcolor{black!52}{--} & \textcolor{black!52}{--} & \textcolor{black!52}{0.0} & \textcolor{black!52}{--} & \textcolor{black!52}{21.16} & \textcolor{black!52}{24.74} & \textcolor{black!52}{$+0.39$} & \textcolor{black!52}{4.94} & \textcolor{black!52}{--} \\
\textcolor{black!52}{FLUX.2-klein-4B ($4$-step distilled)} & \textcolor{black!52}{4 / 4} & \textcolor{black!52}{133.8} & \textcolor{black!52}{30.95} & \textcolor{black!52}{90.79} & \textcolor{black!52}{40.3} & \textcolor{black!52}{0.78 / 0.38} & \textcolor{black!52}{321.2} & \textcolor{black!52}{0.390} & \textcolor{black!52}{22.83} & \textcolor{black!52}{29.38} & \textcolor{black!52}{$+1.07$} & \textcolor{black!52}{5.28} & \textcolor{black!52}{99.5\% / 99.3\%} \\
\textcolor{black!52}{CFG ($w{=}4.0$, Eq.\ NFE)} & \textcolor{black!52}{16 / 32} & \textcolor{black!52}{875.3} & \textcolor{black!52}{27.65} & \textcolor{black!52}{90.30} & \textcolor{black!52}{39.6} & \textcolor{black!52}{0.72 / 0.44} & \textcolor{black!52}{295.6} & \textcolor{black!52}{0.382} & \textcolor{black!52}{22.41} & \textcolor{black!52}{28.00} & \textcolor{black!52}{$+0.92$} & \textcolor{black!52}{5.32} & \textcolor{black!52}{98.5\% / 98.6\%} \\
\textcolor{black!52}{CFG ($w{=}4.0$, Eq.\ Steps)} & \textcolor{black!52}{32 / 64} & \textcolor{black!52}{1723.1} & \textcolor{black!52}{27.09} & \textcolor{black!52}{88.35} & \textcolor{black!52}{40.5} & \textcolor{black!52}{0.73 / 0.45} & \textcolor{black!52}{291.5} & \textcolor{black!52}{0.382} & \textcolor{black!52}{22.48} & \textcolor{black!52}{28.26} & \textcolor{black!52}{$+0.95$} & \textcolor{black!52}{5.32} & \textcolor{black!52}{99.0\% / 98.6\%} \\
\midrule
Unguided ($w{=}1.0$) & 32 / 32 & 875.5 & 23.20 & \textbf{77.30} & 28.5 & 0.52 / \textbf{0.68} & 341.6 & 0.339 & 20.26 & 21.20 & $-0.37$ & 4.88 & -- \\
LoRA-$r32$ ($33.4\text{M}$, $0\%$ drop, unmerged) & 32 / 32 & 1174.2 & 21.56 & 78.81 & 29.3 & 0.57 / 0.64 & 295.7 & 0.331 & 20.25 & 21.47 & $-0.42$ & 4.86 & 54.2\% / 49.2\% \\
\method (no shortcuts, $\alpha{=}0.50$) & 32 / 32 & 891.1 & 20.16 & 80.17 & 30.8 & 0.61 / 0.63 & 279.8 & 0.342 & 20.50 & 22.48 & $-0.19$ & 4.90 & 70.8\% / 62.5\% \\
\method (kept, $s_D{=}1, \alpha{=}0.50$) & 32 / 32 & 920.7 & 31.29 & 83.31 & 24.5 & 0.53 / 0.60 & 419.8 & 0.324 & 19.81 & 20.12 & $-0.70$ & 4.73 & 32.1\% / 27.5\% \\
\rowcolor{gray!10}\method ($16$ steps, $\alpha{=}0.50$) & 16 / 16 & \textbf{456.9} & 19.51 & 80.87 & 35.2 & 0.69 / 0.55 & 241.9 & 0.356 & 21.20 & 24.57 & $+0.26$ & 5.12 & 90.2\% / 86.5\% \\
\rowcolor{gray!10}\method ($\alpha{=}0.35$) & 32 / 32 & 886.3 & \textbf{18.16} & 79.79 & 35.7 & 0.67 / 0.60 & 232.4 & 0.357 & 21.15 & 24.61 & $+0.25$ & 5.08 & 92.4\% / 85.3\% \\
\rowcolor{gray!10}\method ($\alpha{=}0.50$) & 32 / 32 & 886.0 & 19.10 & 81.30 & 36.1 & 0.71 / 0.56 & \textbf{229.5} & \textbf{0.358} & 21.36 & 25.37 & $+0.36$ & 5.15 & 93.8\% / 89.1\% \\
\rowcolor{gray!10}\method ($\alpha{=}0.65$) & 32 / 32 & 886.6 & 20.35 & 82.57 & \textbf{36.7} & \textbf{0.72} / 0.53 & 235.7 & \textbf{0.358} & \textbf{21.51} & \textbf{25.83} & $\mathbf{+0.42}$ & \textbf{5.20} & \textbf{94.2\% / 90.7\%} \\
\bottomrule
\end{tabular}
\end{table}

\begin{table}[!ht]
\caption{\textbf{Zero-shot compositional generation on GenEval and DPG-Bench with FLUX.2-klein-base-4B.} All post-trained models train on CC12M photographs without text dropout and sample $512\times 512$ images in $32$ steps.}\label{tab:app_flux2_comp}
\vspace{3pt}
\centering
\scriptsize
\setlength{\tabcolsep}{2.3pt}
\renewcommand{\arraystretch}{1.05}
\begin{tabular}{lcccccccccccccc}
\toprule
 & & \multicolumn{7}{c}{GenEval~\citep{ghosh2023geneval} ($\uparrow$)} & \multicolumn{6}{c}{DPG-Bench~\citep{hu2024ella} ($\uparrow$)} \\
\cmidrule(lr){3-9}\cmidrule(lr){10-15}
method & st./NFE & Overall & Single & Two & Count & Colors & Pos.\ & Attr.\ & Overall & Global & Entity & Attr.\ & Rel.\ & Other \\
\midrule
\textcolor{black!52}{CFG ($w{=}4.0$, Eq.\ Steps)} & \textcolor{black!52}{32 / 64} & \textcolor{black!52}{0.748} & \textcolor{black!52}{0.994} & \textcolor{black!52}{0.861} & \textcolor{black!52}{0.675} & \textcolor{black!52}{0.904} & \textcolor{black!52}{0.498} & \textcolor{black!52}{0.555} & \textcolor{black!52}{85.35} & \textcolor{black!52}{84.19} & \textcolor{black!52}{88.02} & \textcolor{black!52}{83.88} & \textcolor{black!52}{83.57} & \textcolor{black!52}{80.80} \\
\midrule
Unguided ($w{=}1.0$) & 32 / 32 & 0.390 & 0.822 & 0.338 & 0.263 & 0.646 & 0.153 & 0.118 & 76.52 & 83.59 & 80.02 & 73.94 & 71.58 & 66.80 \\
LoRA-$r32$ ($33.4\text{M}$, $0\%$ drop) & 32 / 32 & 0.351 & 0.831 & 0.283 & 0.222 & 0.545 & 0.120 & 0.105 & 75.05 & 81.46 & 78.60 & 72.23 & 70.34 & 63.60 \\
\method (no shortcuts, $\alpha{=}0.50$) & 32 / 32 & 0.397 & 0.847 & 0.369 & 0.269 & 0.625 & 0.148 & 0.123 & 77.29 & \textbf{83.89} & 80.89 & 75.08 & 73.35 & 67.20 \\
\rowcolor{gray!10}\method ($\alpha{=}0.50$) & 32 / 32 & 0.530 & \textbf{0.956} & 0.543 & 0.431 & \textbf{0.747} & 0.233 & \textbf{0.273} & 80.71 & 77.51 & 83.66 & 78.84 & 76.86 & 74.40 \\
\rowcolor{gray!10}\method ($\alpha{=}0.65$) & 32 / 32 & \textbf{0.537} & 0.953 & \textbf{0.548} & \textbf{0.478} & 0.731 & \textbf{0.253} & 0.260 & \textbf{81.03} & 79.33 & \textbf{84.21} & \textbf{79.00} & \textbf{77.90} & \textbf{74.80} \\
\bottomrule
\end{tabular}
\end{table}

\clearpage
\section{Qualitative Comparisons}\label{app:qualitative}

\begin{figure}[!ht]
\centering
\includegraphics[width=0.94\textwidth]{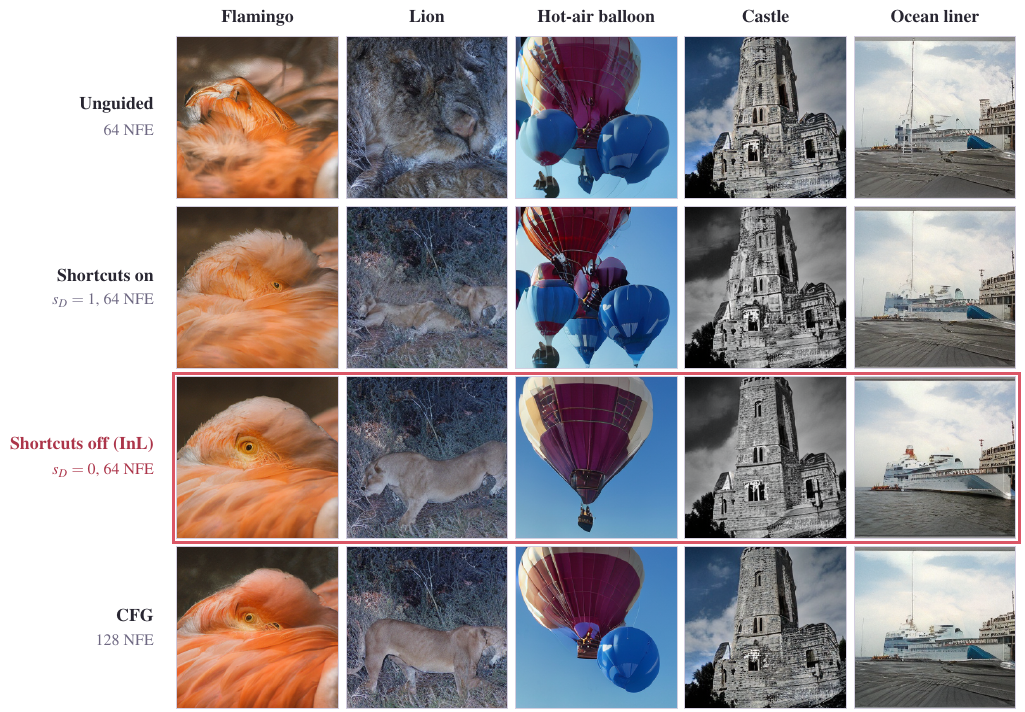}
\caption{\textbf{Additional same-seed comparisons of shortcut removal on SiT-XL/2.} Across five distinct ImageNet classes over $64$ AB2 steps, active shortcuts ($s_D = 1$ at $\alpha = 1.00$) leave samples blurry. Removing them ($s_D = 0$ at $\alpha = 1.00$) restores coherent object geometry and fine detail matching $128$-NFE CFG at half the NFE.}\label{fig:app_qual_layout}
\end{figure}

\begin{figure}[!ht]
\centering
\includegraphics[width=0.94\textwidth]{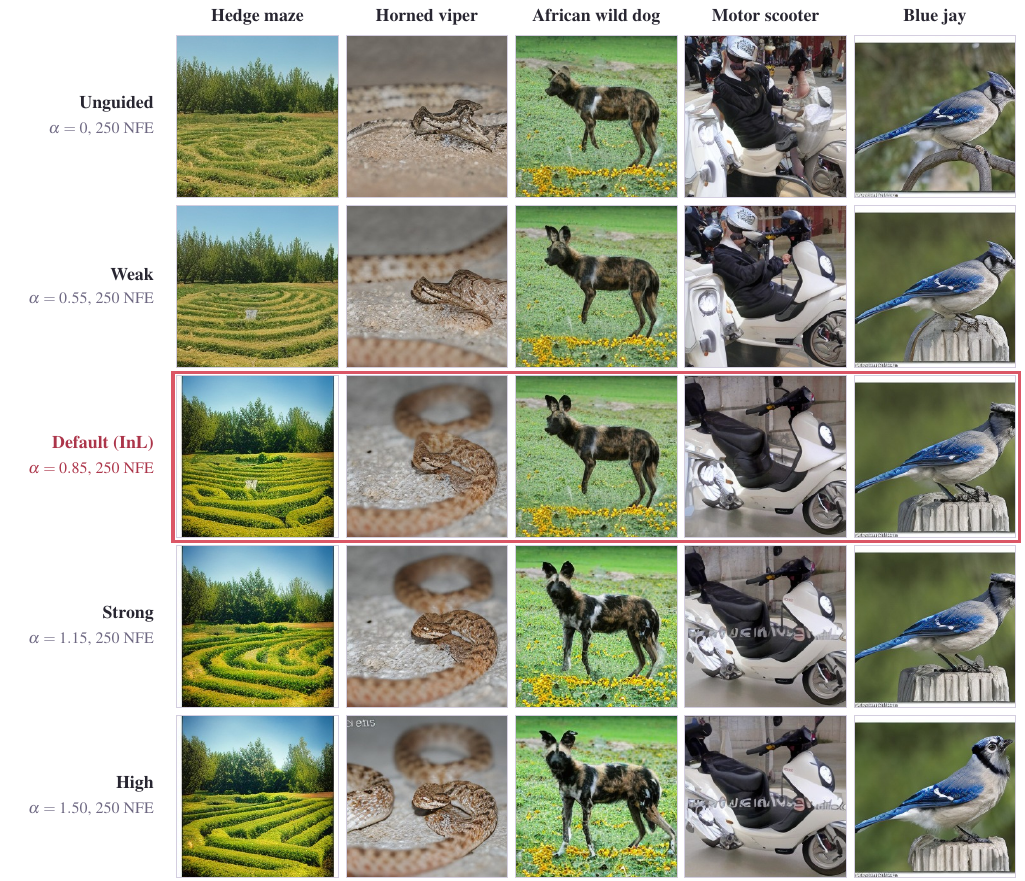}
\caption{\textbf{Continuous inference scale $\alpha$ sweep on frozen SiT-XL/2 without guidance.} Increasing $\alpha$ smoothly strengthens object structure and contrast on shared seeds without retraining. The best balance of structural clarity and natural detail occurs near $\alpha = 0.85$.}\label{fig:app_alpha_sweep}
\end{figure}

\begin{figure}[!ht]
\centering
\includegraphics[width=0.94\textwidth]{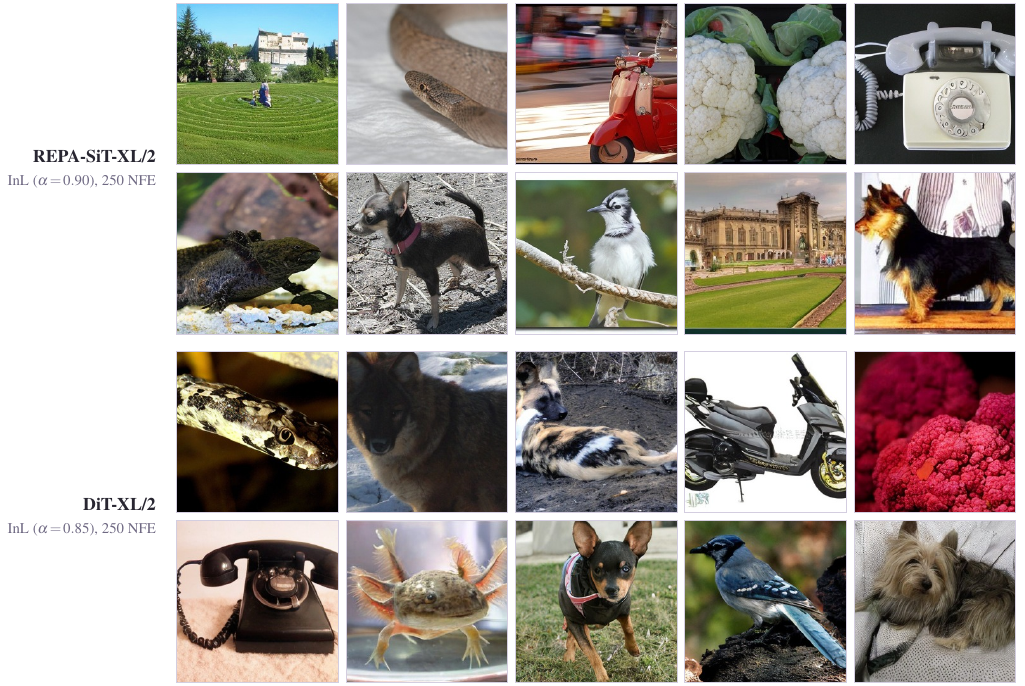}
\caption{\textbf{Diverse ImageNet-256 samples generated without guidance across architectures.} \method produces high-fidelity, varied images on both REPA-SiT-XL/2 ($\alpha = 0.90$) and DiT-XL/2 ($\alpha = 0.85$) in $250$ steps.}\label{fig:app_imagenet_gallery}
\end{figure}

\begin{figure}[!ht]
\centering
\includegraphics[width=0.98\textwidth]{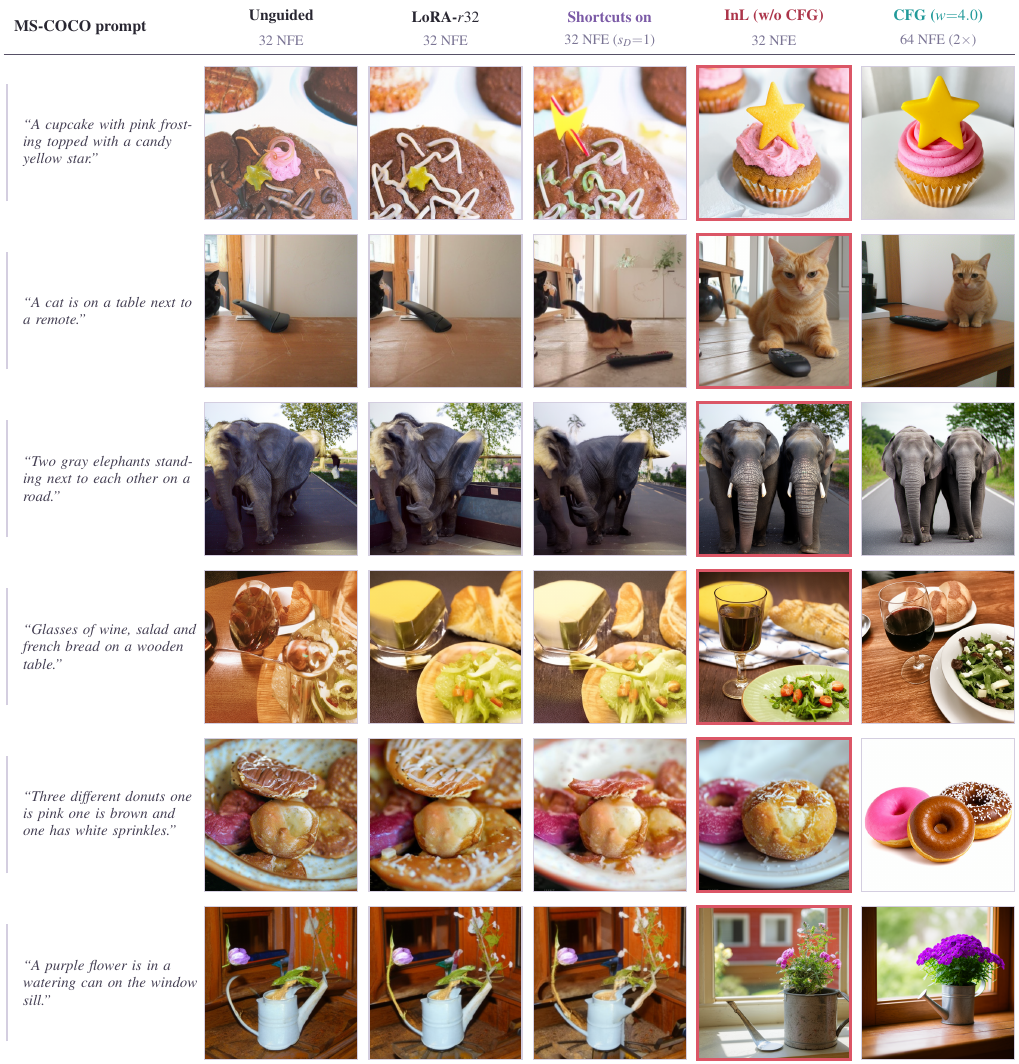}
\caption{\textbf{Zero-shot same-seed comparisons on MS-COCO \texttt{val2017} with FLUX.2-klein-base-4B.} Unguided sampling, rank-$32$ LoRA, and keeping temporary shortcuts active ($s_D = 1$ at $\alpha = 0.50$) leave samples blurry or misaligned. Removing $(D_1, D_2)$ with \method ($\alpha = 0.65$) produces detailed, natural photographs without guidance and avoids the oversaturation of strong CFG ($w = 4.0$).}\label{fig:app_flux2_coco}
\end{figure}

\begin{figure}[!ht]
\centering
\includegraphics[width=0.98\textwidth]{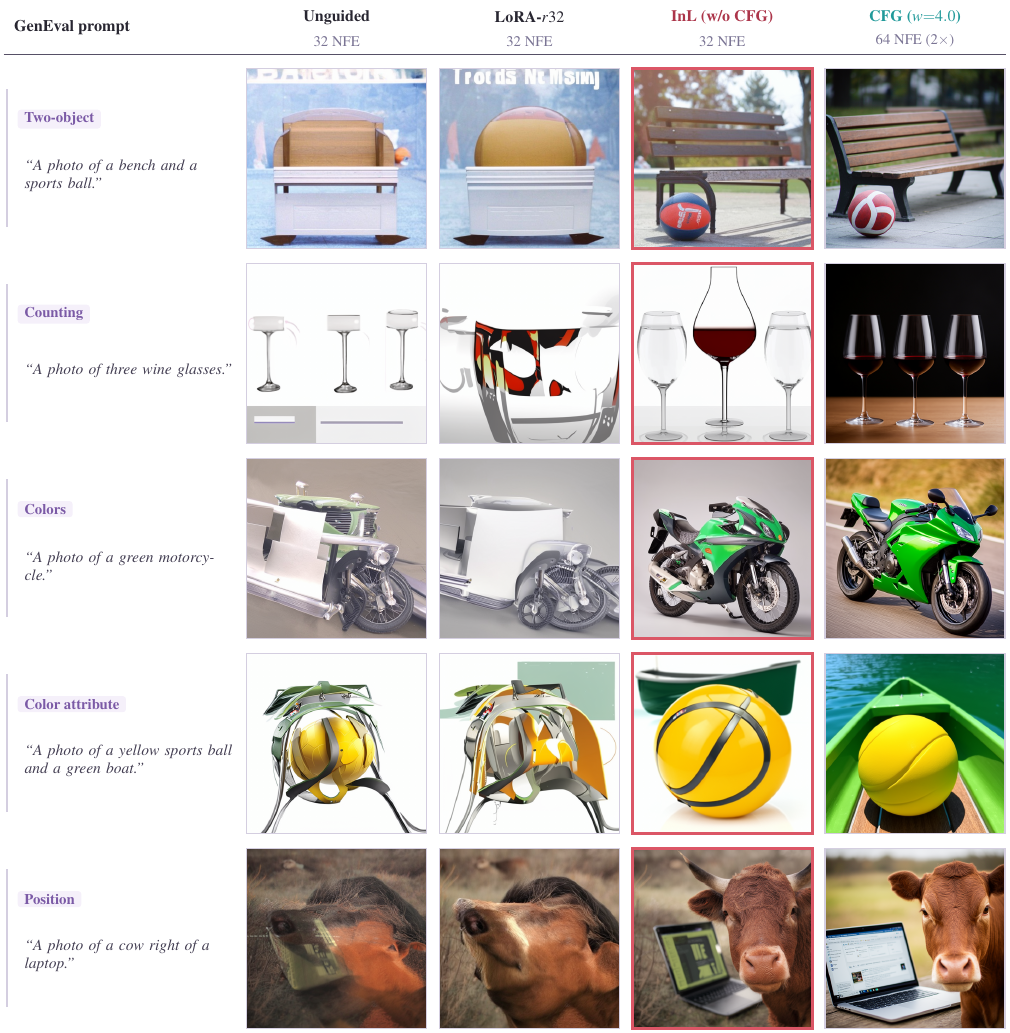}
\caption{\textbf{Zero-shot compositional comparisons on GenEval with FLUX.2-klein-base-4B.} Across object composition, counting, color binding, and spatial position prompts, \method ($\alpha = 0.50$) corrects structural failures of unguided sampling and LoRA-$r32$ at half the NFE of CFG ($w = 4.0$).}\label{fig:app_flux2_geneval}
\end{figure}

\begin{figure}[!ht]
\centering
\includegraphics[width=0.96\textwidth]{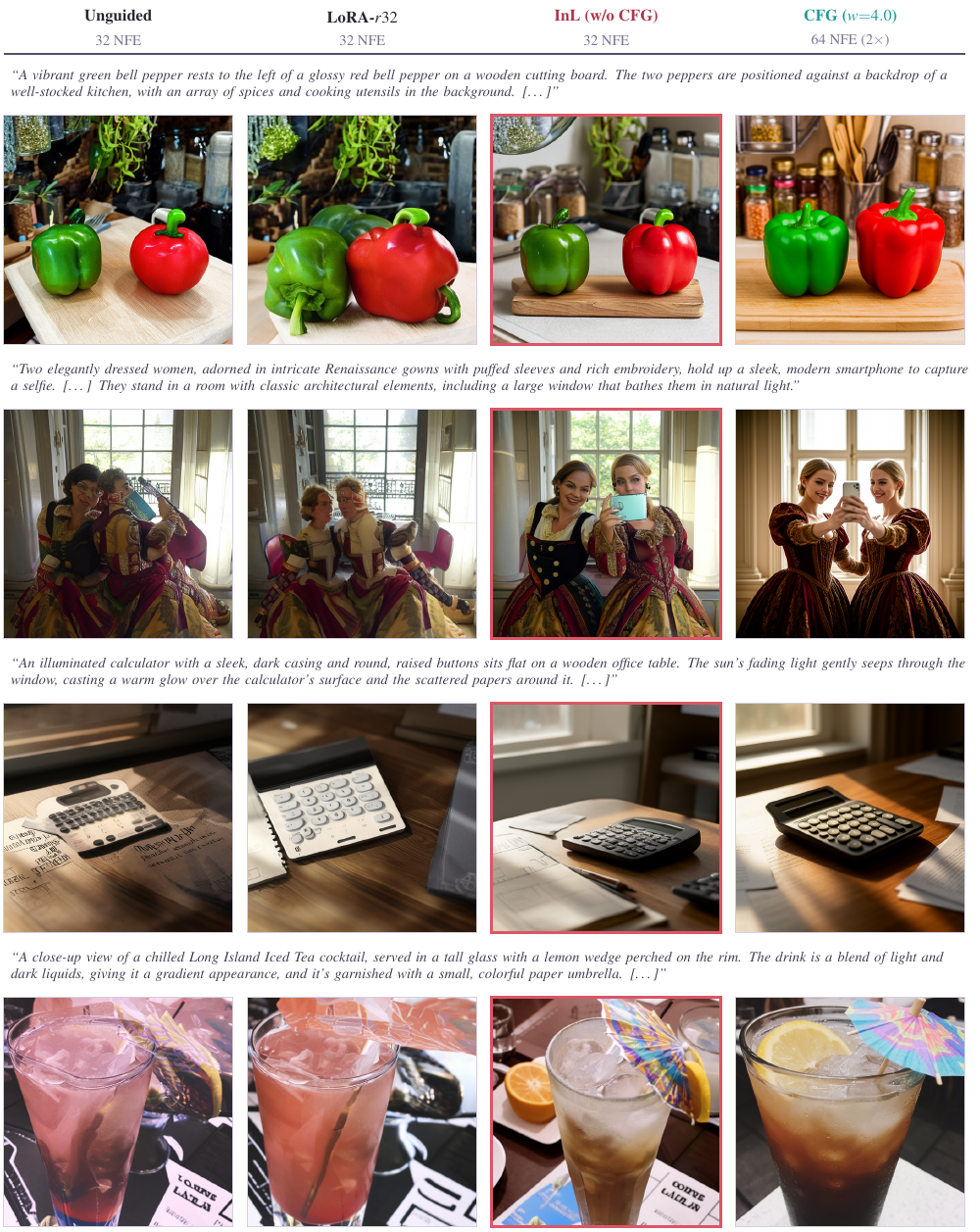}
\caption{\textbf{Zero-shot dense-prompt comparisons on DPG-Bench with FLUX.2-klein-base-4B.} Across long multi-clause prompts, \method ($\alpha = 0.50$) recovers multi-object layout, natural illumination, and fine details over unguided sampling and LoRA-$r32$ at half the NFE of CFG ($w = 4.0$).}\label{fig:app_flux2_dpg}
\end{figure}

\cref{fig:app_qual_layout,fig:app_alpha_sweep,fig:app_imagenet_gallery} show additional ImageNet-256 qualitative comparisons of temporary shortcut removal, continuous inference scaling $\alpha$, and class-conditional samples on REPA-SiT-XL/2 and DiT-XL/2.
\cref{fig:app_flux2_coco,fig:app_flux2_geneval,fig:app_flux2_dpg} provide paired zero-shot comparisons on MS-COCO \texttt{val2017}, GenEval, and DPG-Bench with frozen FLUX.2-klein-base-4B.

\clearpage

\clearpage

\clearpage

\clearpage

\clearpage

\end{document}